\documentclass[10pt, journal, compsoc]{IEEEtran}

\usepackage{amsmath,amsfonts}
\usepackage{amsthm,amssymb}
\usepackage{mathrsfs}
\usepackage{algorithmic}
\usepackage{array}
\usepackage{amsfonts}
\usepackage[ruled,vlined,linesnumbered]{algorithm2e}
\usepackage{tikz}
\usepackage{makecell}
\usepackage{stfloats}
\usepackage{url}
\usepackage{verbatim}
\usepackage{graphicx}

\usepackage{cite}

\usepackage{bm}
\usepackage{booktabs}
\usepackage{booktabs}
\usepackage{multirow}
\usepackage{caption3}
\usepackage{caption}
\usepackage{xcolor}
\usepackage{float}
\usepackage{diagbox}
\usepackage{color}
\usepackage{pifont}
\usepackage{threeparttable}
\usepackage{float}
\usepackage{subfig}

\usepackage{hyperref}
\hypersetup{colorlinks=true,linkcolor=red}

\usepackage{colortbl}

\usepackage{ragged2e}

\definecolor{wdcolor_add}{RGB}{128,0,255}

\definecolor{wdcolor_q}{RGB}{255,0,0}

\definecolor{skyblue}{RGB}{135,206,235}

\newfloat{codefloat}{tbp}{lop}
\floatname{codefloat}{Algorithm}
\DeclareCaptionFormat{blue}{\color{blue}#1#2#3}
\usepackage{xcolor}
\usepackage{marvosym}

\begin{document}

\title{ControlEarth: Controllable Ultra-High-Resolution Image Generation for Earth Observation}

\author{
\normalsize
Ziqi Ye,
Zepeng Xin,
Zhen Zou,
Danfeng Li,
Ziyang Gong,
Hongruixuan Chen,
Di Wang,
Xiaoxing Hu,
Dongshuo Yin,
Zhihang Zhong, 
Yue Zhou, 
Xiangyong Cao, 
Xue Yang, 
Yansheng Li, 
Haifeng Li, 
Feng Xu, 
Haipeng Wang, 
Junchi Yan

\thanks{

This work was supported by VisionXLab at Shanghai Jiao Tong University and the Shanghai Innovation Institute with data and computing resources.\\ Corresponding author: Xue Yang (yangxue-2019-sjtu@sjtu.edu.cn).
}

}

\markboth{Journal of \LaTeX\ Class Files,~Vol.~XX, No.~XX, XXX~XXXX}%
{Shell \MakeLowercase{\textit{et al.}}: Bare Demo of IEEEtran.cls for Computer Society Journals}

\IEEEtitleabstractindextext{%
\begin{abstract}
\justifying
Training models to interpret Earth observation (EO) imagery requires diverse images paired with reliable annotations, motivating controllable synthesis as a scalable source of supervision. Useful synthetic EO scenes require radiometric realism, accurate semantic layouts, and long-range spatial context, yet pixel-aligned control at $4096\times4096$ poses substantial spatial-conditioning and attention-memory bottlenecks. We introduce \textbf{ControlEarth}, a framework for direct 4K EO image generation guided by semantic layouts, injecting regional category prompts and structural conditions into a pretrained multimodal flow-matching Transformer. Its Memory-Efficient Regional Hybrid Attention (MERHA) decouples unmasked global visual context from spatially restricted regional text access, fusing both branches exactly via online log-sum-exp partition statistics without materializing dense joint masks. We also construct \textbf{ControlEarth-4K}, a dataset of 161,012 $4096\times4096$ EO images paired with dense semantic maps. Against 26 competing methods, ControlEarth achieves the best results on 10 of 12 generation metrics. With fixed real training sets, adding four times as many synthetic images improves all six evaluated downstream tasks under both in-domain and few-shot settings, and improves segmentation across four domain transfer directions. These results establish controllable 4K synthesis as an effective data augmentation resource for Earth observation. Our project homepage is available at \url{https://conquer997.github.io/ControlEarth/}.
\end{abstract}
}

\maketitle
\IEEEdisplaynontitleabstractindextext
\IEEEpeerreviewmaketitle

\IEEEraisesectionheading{
\section{Introduction}\label{sec:introduction}}

\IEEEPARstart{E}{arth} observation (EO) imagery supports land-cover mapping, infrastructure monitoring, and environmental assessment through tasks such as scene classification, object detection, and semantic segmentation. EO benchmarks cover scene classification and image tagging~\cite{long2021creating,xia2017aid,cheng2017resisc45,sumbul2019bigearthnet}, object detection~\cite{xia2018dota}, and dense land cover mapping~\cite{openearthmap,demir2018deepglobe,wang2021loveda}. Collecting representative training data remains difficult because geographic variation and acquisition conditions produce diverse appearances, while detailed annotation requires substantial effort. Synthetic images can supplement training data for recognition~\cite{he2023synthetic,trabucco2024augmentation}. For tasks that require a label at each pixel, generative models can also produce images with dense annotations~\cite{wu2023datasetdm,nguyen2023datasetdiffusion,yang2023freemask}. For this purpose, a generated image must reproduce realistic EO content and remain consistent with the label used to train the downstream model.

\begin{figure*}[!t]
    \centering
    \includegraphics[width=\textwidth,pagebox=cropbox]{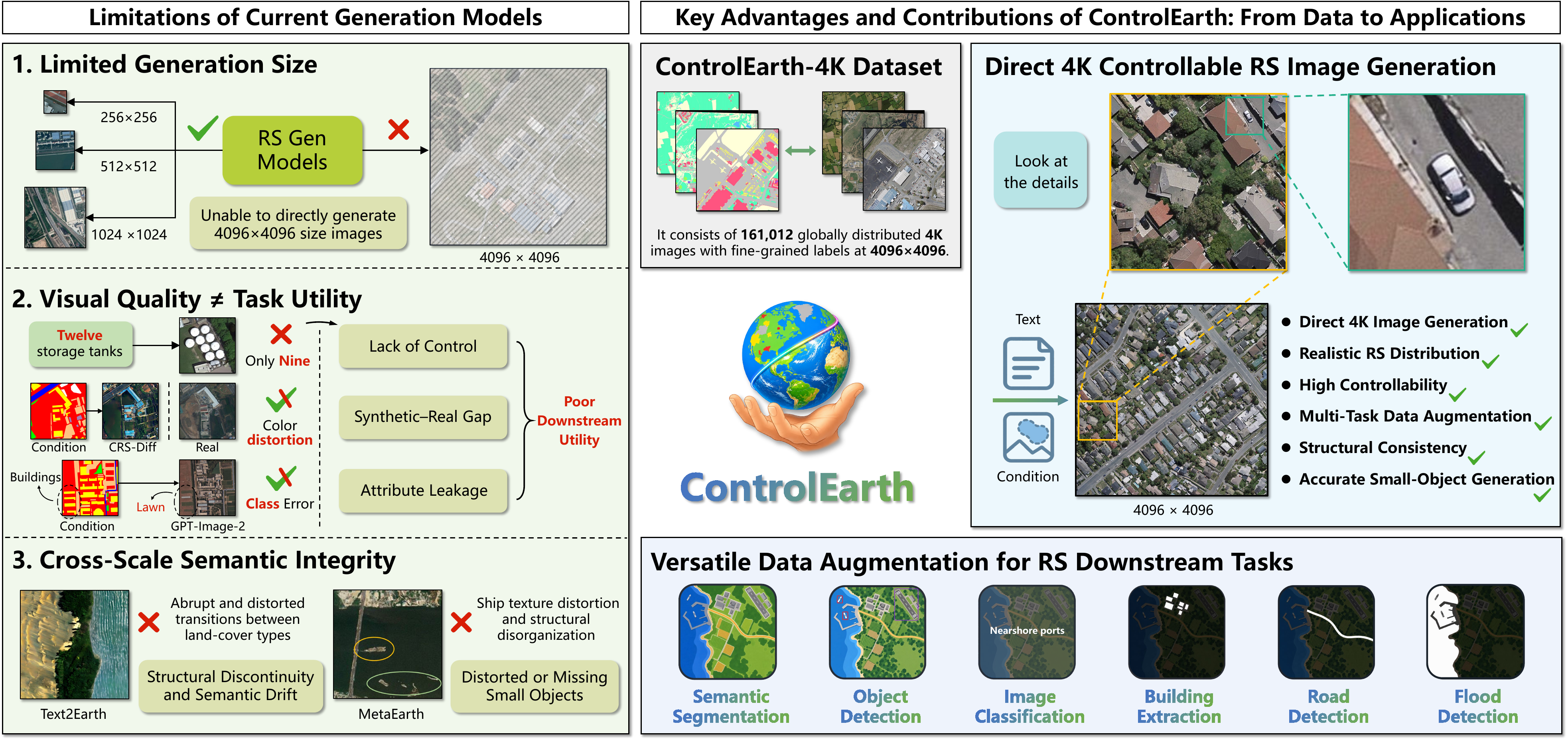}
    \caption{Motivation and scope of ControlEarth. Left: representative limitations of existing generators include restricted output sizes, imperfect layout control, discrepancies in appearance relative to real EO imagery, semantic attribute leakage, and disrupted structures or small objects. Center and right: ControlEarth combines the ControlEarth-4K dataset of 161,012 paired images and semantic maps with direct $4096\times4096$ generation under semantic guidance. The enlarged vehicle illustrates local detail, while the six applications connect controllable synthesis to task specific data augmentation.}
    \label{teaser}
\end{figure*}

These requirements are particularly demanding over large EO scenes. At a fixed ground sampling distance, increasing image dimensions expands geographic coverage, bringing more objects, land-cover transitions, and spatial relationships into the same image. A complete scene may contain vehicles and aircraft alongside extensive buildings, roads, vegetation, and water bodies. Generating such content requires fine local detail together with consistency across the surrounding scene. Spatial conditions specify this geometry directly. Semantic maps trace region boundaries~\cite{wang2018pix2pixhd,park2019spade}, while object layouts specify where individual instances should appear~\cite{li2023gligen,zheng2023layoutdiffusion,wang2024instancediffusion}. Edges and depth maps offer additional control over scene structure~\cite{zhang2023controlnet,mou2024t2iadapter}. Missing objects, displaced boundaries, and incorrect categories can therefore introduce inconsistent supervision even when the generated textures appear plausible. As illustrated in Fig. \ref{teaser}, useful synthesis must address appearance, layout correspondence, and the preservation of small objects within a shared scene context.

Existing research provides several components for this goal. Dedicated EO generators incorporate text, acquisition metadata, and spatial conditions to model overhead imagery~\cite{khanna2024diffusionsat,liu2025text2earth,tang2024crsdiff,sastry2024geosynth,zhang2026any2rsi, pang2024hsigene}. High-resolution generators use progressive synthesis or adaptation at the target image size to produce larger outputs~\cite{du2024demofusion,ren2024ultrapixel,zhang2025diffusion4k}. Two requirements arise when generating a complete 4K scene under semantic control. Each training image needs a semantic map that covers the same extent. During generation, the model must enforce local constraints while allowing distant regions to exchange information. Here, 4K denotes an image size of $4096\times4096$ pixels, and direct generation means sampling the complete target latent grid throughout inference.

The computational challenge becomes acute when spatial constraints are represented by a dense attention mask over the joint text, image, and condition sequence. With fixed latent compression, doubling both image dimensions quadruples the image token count and increases the number of image–image attention entries sixteenfold. Memory-efficient attention kernels reduce the storage of intermediate scores \cite{dao2022flashattention}, but a separately materialized dense access mask can still require quadratic storage. This motivates a representation that stores the regional restrictions compactly while retaining global visual interactions.

We introduce \textbf{ControlEarth}, a framework for direct 4K EO image generation guided by semantic layouts. ControlEarth integrates regional category prompts and structural conditions into a pretrained FLUX.2 Transformer through the image conditioning interface of OminiControl~\cite{tan2024ominicontrol}. Its central component, Memory Efficient Regional Hybrid Attention (MERHA), separates image attention into global visual interactions and spatially restricted access to regional text. Compact masks encode the regional restrictions, and the branch outputs are combined using their softmax normalization statistics. Blockwise computation accumulates the required normalization statistics without storing all visual attention scores simultaneously. Together, these operations reduce mask and score storage while preserving the permitted interactions over the complete canvas.

To supply supervision at the same spatial extent, we construct \textbf{ControlEarth-4K}, comprising 161,012 pairs of $4096\times4096$ EO images and semantic segmentation maps. The collection combines public aerial and satellite imagery with automated semantic annotation and manual filtering. Each sample provides appearance and layout information over the same complete canvas, enabling training with both broad land-cover regions and small objects. The dataset and the attention design address complementary requirements: paired 4K supervision defines the desired spatial correspondence, while the model provides a way to use it during full-canvas generation.

\begin{figure}[!t]
    \centering
    \includegraphics[
        width=\columnwidth,
        pagebox=cropbox
    ]{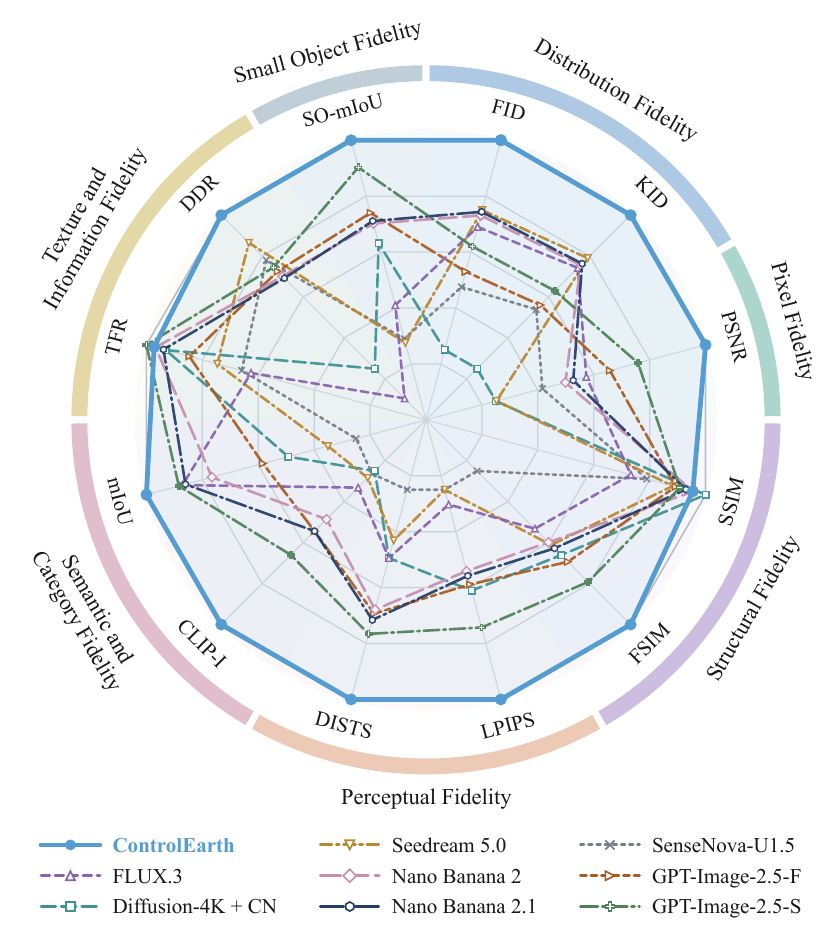}
    \caption{Illustrative comparison of ControlEarth and eight representative methods across 12 metrics spanning seven fidelity dimensions. ControlEarth achieves the best performance on 10 evaluation metrics and the second-best on one, demonstrating its strong generation capability.}
    \label{fig:radar_comparison}
\end{figure}

We evaluate ControlEarth through generation quality, layout adherence, and downstream data augmentation. In comparison with 26 methods, it achieves the best reported results on 10 of 12 generation metrics, including one tie, and an FID of 20.85, which is 39.4\% lower than the best baseline FID. Fig.~\ref{fig:radar_comparison} summarizes the relative performance of ControlEarth and eight representative methods across 12 metrics spanning seven fidelity dimensions. With the real training and test sets fixed within each setting, adding four synthetic images per real training image improves all six evaluated downstream tasks under both in-domain and few-shot settings. Synthetic augmentation also improves semantic segmentation across four domain transfer directions.

This article extends our previous conference papers, OF-Diff~\cite{ye2026ofdiff} (ICLR 2026) and Seg2Any~\cite{li2025seg2any} (NeurIPS 2025).

\footnote{OF-Diff studied controllable synthesis for detector training, while Seg2Any introduced semantic and structural conditioning for layout-guided generation. This journal version adds memory efficient regional hybrid attention for direct 4K generation, introduces the paired ControlEarth-4K dataset, and expands downstream evaluation from object detection to six tasks.}
Our contributions are threefold:

(1) We propose ControlEarth for direct 4K EO image generation under semantic layout guidance. Its Memory Efficient Regional Hybrid Attention reduces attention mask and score storage while retaining global visual interactions and regional semantic access constraints.

(2) We construct ControlEarth-4K, a collection of 161,012 paired 4K images and semantic maps that provides dense spatial supervision for controllable generation over complete EO scenes.

(3) We conduct a comprehensive evaluation against 26 generation methods and examine synthetic augmentation across six downstream tasks, including in-domain and few-shot learning and cross-domain segmentation.

\section{Related Work}\label{sec:related works}

\subsection{Large Image Generation}
\label{sec:related_large_images}
Generating images with large pixel dimensions requires coherent scene organization together with sufficient local detail. Some methods coordinate diffusion across overlapping regions to keep a larger canvas consistent~\cite{bartal2023multidiffusion,lee2023syncdiffusion}. Others adapt pretrained models to larger feature grids by adjusting receptive fields, changing feature resolution, or combining information across scales~\cite{he2024scalecrafter,zhang2024hidiffusion,huang2024fouriscale,qiu2025freescale}. DemoFusion~\cite{du2024demofusion} adapts pretrained latent diffusion models without additional training through progressive upscaling, skip residuals, and dilated sampling.
UltraPixel~\cite{ren2024ultrapixel} uses semantic representations from lower resolutions to guide synthesis, with implicit neural representations and scale aware normalization supporting multiple output sizes.
The distinction concerns where high resolution content is formed: some approaches expand an intermediate image, whereas others sample a latent grid at the final target size.

Direct synthesis has also benefited from architectural advances and suitable training data. SANA~\cite{xie2025sana} combines strong latent compression with linear attention to support efficient generation up to $4096\times4096$ pixels. Latent compression reduces the visual sequence length, while linear attention limits the growth of attention computation as image dimensions increase.
Diffusion-4K~\cite{zhang2025diffusion4k} introduces the Aesthetic-4K benchmark and wavelet based fine tuning for direct 4K synthesis.
UltraHR-100K~\cite{zhao2025ultrahr} provides 106,117 captioned high resolution images and improves detail learning through timestep sampling and frequency regularization.
These studies primarily investigate generation from textual descriptions. ControlEarth focuses on preserving prescribed semantic layouts throughout a complete 4K canvas, combining dense paired supervision with scalable regional control.

\subsection{Earth Observation Image Generation}
\label{sec:related_rs_generation}
EO models can synthesize overhead imagery from text~\cite{sebaq2024rsdiff} or generate one observation modality from another~\cite{jakubik2025terramind}. DiffusionSat~\cite{khanna2024diffusionsat} conditions satellite synthesis on acquisition metadata, including geolocation, while Text2Earth~\cite{liu2025text2earth} combines Git-10M with text and ground sampling distance conditioning.
GeoCore-9B~\cite{do2026geocore} investigates a flow matching Transformer trained from scratch on EO imagery, incorporating text, coordinates, and ground sampling distance alongside semantic alignment with a specialist teacher.
MetaEarth~\cite{yu2024metaearth} builds larger scenes through hierarchical generation and spatial expansion. ControlEarth instead follows a prescribed layout on a latent grid that spans the target image from the outset.

Spatial guidance can come from land cover masks~\cite{deng2025graphprior,liu2025hyseggan}, street maps~\cite{xiong2025opgen,ziashahabi2025osmgen}, or geographic polygons with semantic attributes~\cite{cher2026vectorsynth}. CRS-Diff~\cite{tang2024crsdiff} integrates text, metadata, and image conditions through multiscale feature fusion. GeoSynth~\cite{sastry2024geosynth} combines image derived layouts with textual or geographic style control, and Any2RSI~\cite{zhang2026any2rsi} aligns heterogeneous spatial inputs through a shared control adapter while enriching textual descriptions.
For object layouts, AeroGen~\cite{tang2025aerogen} supports horizontal and rotated bounding boxes and combines generation with diversity control and sample filtering.
CC-Diff~\cite{zhang2024ccdiff} models dependencies between foreground objects and their backgrounds; CC-Diff++~\cite{zhang2025ccdiffpp} further incorporates joint contextual feature extraction and reference retrieval.
OF-Diff~\cite{ye2026ofdiff} uses structural shape priors and online distillation to preserve object morphology, enabling inference without real image references.
These approaches emphasize object geometry and compatibility with the surrounding scene as explicit factors in controllable synthesis.

The downstream task determines which annotations the generated images must preserve. Detection requires objects at the specified locations~\cite{tang2025aerogen,ye2026ofdiff}, whereas segmentation requires agreement with dense labels~\cite{toker2024satsynth,yang2026todsynth,xu2025segmentationldm}.
Synthetic EO datasets also provide supervision for 3D scene understanding~\cite{song2024synrs3d}. Temporal generators synthesize observations of how a scene changes between acquisitions~\cite{zheng2024changen2,zang2025changediff,zhao2026changebridge}. We examine how images generated from complete 4K layouts contribute to training across six interpretation tasks.

\begin{figure}[!t]
    \centering
    \includegraphics[
        width=\columnwidth,
        pagebox=cropbox
    ]{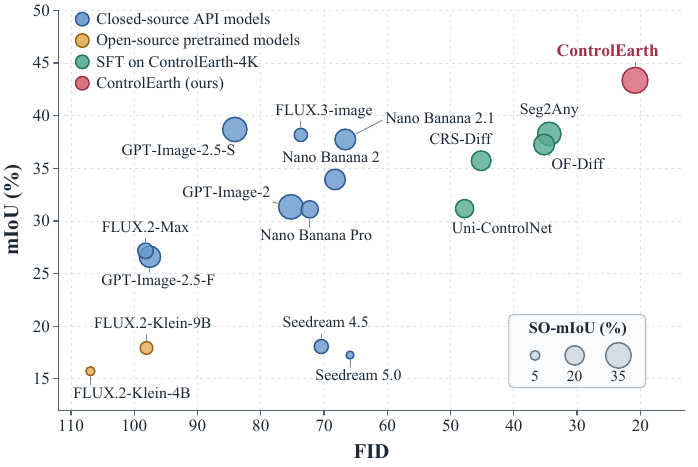}
    \caption{Comparison of image generation methods using FID, mIoU, and SO-mIoU. Better performance lies toward the upper right, with larger bubbles indicating higher SO-mIoU.}
    \label{fig:fid_miou_somiou}
\end{figure}

\section{Method}\label{sec:method pipeline}
We present the overall framework of ControlEarth in Section~\ref{overview}, followed by semantic and structural conditioning in Section~\ref{sec:conditioning}. Section~\ref{sec:regional_attention} introduces memory efficient regional hybrid attention. The training objective and generation procedure are described in Section~\ref{sec:training_objective}.

\subsection{Overview of ControlEarth}
\label{overview}
\begin{figure*}[!t]
    \centering
    \includegraphics[width=\textwidth,pagebox=cropbox]{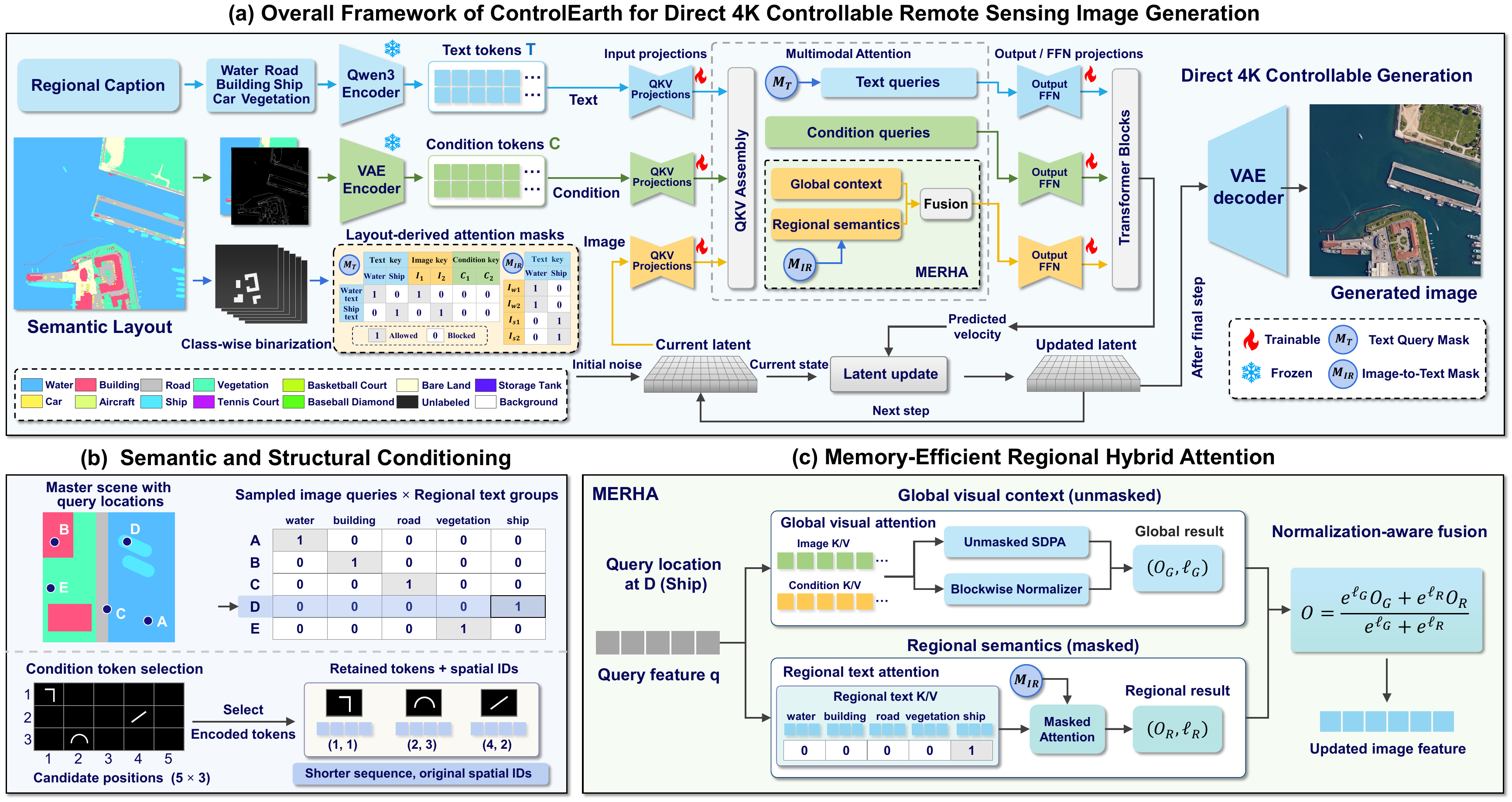}
    \caption{Overview of ControlEarth. (a) Regional text and a structural condition guide successive updates to the image latent. The VAE decodes the final latent into a $4096\times4096$ image. (b) Layout masks link image locations to regional text. Selected condition tokens retain their original coordinates. (c) MERHA combines global visual attention with masked attention to regional text, weighting the two outputs in proportion to their softmax partition functions.}
    \label{controlearthmain}
\end{figure*}

ControlEarth synthesizes images of $4096\times4096$ pixels conditioned on semantic layouts. Given a layout $S$, the task is to generate an image $x$ whose semantic content and spatial organization follow the prescribed regions. As illustrated in Fig.~\ref{controlearthmain}(a), regional category names are encoded by a frozen Qwen3 text encoder, while an entity contour map or a filled semantic map is encoded by a frozen variational autoencoder (VAE). These representations provide complementary semantic and structural guidance. Layout masks associate regional text with image locations, and aligned positional embeddings establish correspondence between condition and image features. The resulting text tokens $T$, condition tokens $C$, and image tokens $I_\sigma$ form the inputs to a conditional FLUX.2 Transformer.

Sampling starts from a latent grid spanning the target image. At each step, the Transformer projects the text, condition, and image tokens into queries, keys, and values for shared attention. Low rank adapters modify the pretrained projections. After the Transformer blocks refine the features, the image output head predicts the velocity used to update the latent. To accommodate long visual sequences, memory efficient regional hybrid attention separates global visual interactions from spatially restricted access to regional text. The two outputs are combined through their normalization statistics, retaining their relative contributions to a shared attention distribution. Compact access masks and blockwise normalizer computation control the associated memory overhead. Repeated latent updates produce the final state, which is reconstructed by the VAE decoder.

\subsection{Semantic and Structural Conditioning}
\label{sec:conditioning}
Layout conditioning combines explicit semantic correspondence with structural guidance. Let $\{(p_j,m_j)\}_{j=1}^{J}$ denote the category prompts and binary masks derived from $S$, with $m_j\in\{0,1\}^{H\times W}$. Each mask groups the pixels assigned to one prescribed category, including disconnected components. The text encoder processes each category name $p_j$ separately, and the resulting sequences are concatenated into the regional text sequence $T$. These prompts provide category information, while the masks determine spatial correspondence and the construction of structural conditions.

\noindent\textbf{Regional Semantic Binding.}
Regional Semantic Binding (RSB) associates each regional prompt with its prescribed spatial support through a semantic attention mask~\cite{li2025seg2any}. Let $\mathcal T_j$ contain the token indices of $p_j$, and let $\mathcal I_j$ contain the image token indices covered by $m_j$ after nearest neighbor alignment to the image grid. We write $\mathcal T=\bigcup_j\mathcal T_j$ and $\mathcal I$ for all text and image indices, respectively. For query index $q$ and key index $k$, the semantic access rule is
\begin{equation}
M_{\mathrm{sem}}[q,k]=
\begin{cases}
1, & q,k\in\mathcal T_j,\\
1, & q\in\mathcal T_j,\ k\in\mathcal I_j,\\
1, & q\in\mathcal I_j,\ k\in\mathcal T_j,\\
1, & q,k\in\mathcal I,\\
0, & \text{otherwise},
\end{cases}
\label{eq:sem-align}
\end{equation}
where any $j\in\{1,\ldots,J\}$ can satisfy the first three cases. Each regional prompt exchanges information with its corresponding image region, while text groups remain separated. Image tokens retain global interactions, allowing distant regions to share visual context. Locations outside the prescribed masks have no regional text access but still participate in these visual interactions. An explicitly labeled background category is treated as a prescribed region, distinct from an unassigned location. Fig.~\ref{controlearthmain}(b) illustrates the correspondence between sampled image queries and regional text groups.

\noindent\textbf{Structural Conditioning.}
Structural Conditioning (SC) supplies explicit spatial guidance by constructing a condition image from the layout and injecting its encoded features into the Transformer. An entity contour map~\cite{li2025seg2any} represents geometry through the union of regional boundaries:
\begin{equation}
U_{\mathrm{gray}}(u,v)
=\max_{1\leq j\leq J}\operatorname{Contour}(m_j)(u,v).
\label{eq:condition_contours}
\end{equation}
Here, $(u,v)$ indexes pixels and $\operatorname{Contour}$ extracts a binary boundary map. Replicating $U_{\mathrm{gray}}$ across three channels yields the condition image $U$. Alternatively, a filled semantic map is constructed as $U(u,v)=\pi(S(u,v))$, where $\pi$ maps category identifiers to colors. The former emphasizes boundaries; the latter preserves occupied regions. Both use the same conditional interface, with the regional masks supplying semantic correspondence independently of the selected representation.

Following the image condition interface of OminiControl~\cite{tan2024ominicontrol}, a frozen VAE encodes $U$ into latent features, which are packed and projected into condition tokens $C$. The noisy latent $z_\sigma$ is projected into the image sequence $I_\sigma$, preserving its spatial grid. Condition tokens participate in shared multimodal attention with text and image tokens. Rotary position embeddings align condition and image features in a common spatial coordinate system. Coordinates are scaled when the condition grid is coarser, preserving location correspondence across the two grids.

Low rank adaptation (LoRA)~\cite{hu2022lora} introduces trainable updates into the Transformer projections. Each active adapter contributes
\begin{equation}
\Delta W_b=B_bA_b,\qquad
W'=W+\sum_{b\in\mathcal A}\Delta W_b,
\label{eq:branch_lora}
\end{equation}
where $W\in\mathbb R^{d_{\mathrm{out}}\times d_{\mathrm{in}}}$ is frozen and $\mathcal A$ indexes the active adapters for a projection. The factors $A_b\in\mathbb R^{r\times d_{\mathrm{in}}}$ and $B_b\in\mathbb R^{d_{\mathrm{out}}\times r}$ define an update of rank at most $r\ll\min(d_{\mathrm{in}},d_{\mathrm{out}})$; fixed adapter scaling is absorbed into the factors. Each adapter uses $r(d_{\mathrm{in}}+d_{\mathrm{out}})$ parameters in place of updating the full projection. Separate adapter parameters serve the image and condition paths through shared base transformations. Text projections also receive low rank updates. These updates are distributed across attention and feedforward projections, allowing conditioning to influence successive feature transformations. Condition features use dedicated modulation with a fixed zero timestep embedding, whereas image features use the current timestep. This distinguishes clean structural guidance from the evolving noisy state.

\noindent\textbf{Condition Token Selection.}
Condition Token Selection (CTS) reduces the condition sequence by retaining tokens at locations containing structural signal. Sparse contour maps leave many spatial cells without such signal. We construct retention indices from the condition image on a grid aligned with the packed latent features. After mapping black background values to zero, cells with nonzero aggregated signal are retained. The same indices select encoded condition tokens and their original position IDs, as shown in Fig.~\ref{controlearthmain}(b). This preserves their spatial correspondence while reducing the number of condition keys and values processed by attention. The image sequence and its regional semantic masks remain intact. Selection also applies to filled conditions, for which more occupied cells generally remain active.

\subsection{Memory Efficient Regional Hybrid Attention}
\label{sec:regional_attention}
At large image sizes, visual tokens dominate the joint sequence. Let $N_T$, $N_I$, and $N_C$ denote the regional text, image, and retained condition lengths, and let $N_{\mathrm{ALL}}=N_T+N_I+N_C$. A dense joint access mask requires $\mathcal O(N_{\mathrm{ALL}}^2)$ entries, with additional quadratic storage if attention scores are materialized. With fixed latent downsampling and token packing, doubling both image dimensions quadruples the image token count and increases the image attention matrix size sixteenfold. Yet the restrictions are concentrated in interactions involving regional text: image and condition tokens share global visual context. Memory Efficient Regional Hybrid Attention (MERHA) exploits this structure to separate compact access constraints from the long visual sequence.

\noindent\textbf{Compact access masks.}
Using the logical token order $[T,I_\sigma,C]$, we retain two rectangular masks:
\begin{equation}
\begin{aligned}
M_T&=\big[
M_{\mathrm{sem}}[\mathcal T,\mathcal T\cup\mathcal I]
\quad \mathbf 0_{N_T\times N_C}
\big],\\
M_{IR}&=M_{\mathrm{sem}}[\mathcal I,\mathcal T].
\end{aligned}
\label{eq:compact_masks}
\end{equation}
The masks have dimensions $N_T\times N_{\mathrm{ALL}}$ and $N_I\times N_T$, respectively, since all text tokens belong to regional prompts. Each category mask is repeated over all tokens of its prompt when constructing $M_{IR}$. Its transpose is the image key subblock of $M_T$, so the two masks implement the same regional correspondence for different query types. Equation~\eqref{eq:compact_masks} specifies logical subblocks: they are constructed directly from aligned region masks and text group indices, without allocating $M_{\mathrm{sem}}$ as a dense matrix. The unrestricted visual blocks require no stored spatial mask. The zero condition block in $M_T$ blocks direct text queries to condition keys. Text queries use $M_T$ over the joint key sequence, while condition queries attend to image and condition keys. Thus, condition information reaches regional text through image features. The masks encode permitted access with one and blocked access with zero; their additive form is obtained by elementwise logarithms, with $\log 0=-\infty$. Padding is excluded from all valid key sets. We omit batch and head dimensions below, and use indices of valid tokens.

\noindent\textbf{Partitioned image attention.}
Image queries access two complementary key/value groups: global visual context and regional text. Subscripts identify the source modality of each projected query, key, or value. For one head, $Q_I$ has $N_I$ rows, while $K_I$, $K_C$, and $K_T$ have $N_I$, $N_C$, and $N_T$ rows, respectively. All use the common head width $d_h$, and each value sequence matches its keys. The partition is
\begin{equation}
\begin{aligned}
K_G&=[K_I;K_C],& V_G&=[V_I;V_C],\\
K_R&=K_T,& V_R&=V_T,\\
\Lambda_G&=\frac{Q_IK_G^\top}{\sqrt{d_h}},&
\Lambda_R&=\frac{Q_IK_R^\top}{\sqrt{d_h}}+\log M_{IR}.
\end{aligned}
\label{eq:attention_partition}
\end{equation}
Here, semicolons denote sequence concatenation. As depicted in Fig.~\ref{controlearthmain}(c), the same image query retrieves global visual context without a spatial mask and regional semantics under $M_{IR}$. The former supports interactions across the full canvas and with structural conditions; the latter selects the category information assigned to each query location. These branches are two computations within the same attention layer.

For $s\in\{G,R\}$, the branch output and its normalization statistic are
\begin{equation}
\begin{aligned}
O_s&=\operatorname{softmax}(\Lambda_s)V_s,\\
\ell_s[q]&=\log Z_s[q]
=\log\sum_k\exp\big(\Lambda_s[q,k]\big).
\end{aligned}
\label{eq:branch_statistics}
\end{equation}
Softmax is evaluated over keys. Each $\ell_s[q]$ is a scalar for one query and one head, whereas $O_s[q]$ is a feature vector. When a query has no allowed regional key, we set $Z_R[q]=0$, $\ell_R[q]=-\infty$, and its regional output to zero through safe masked evaluation.

\noindent\textbf{Normalization aware fusion.}
Independently normalized outputs must be weighted by their contributions to the joint partition function. Their fusion is
\begin{equation}
O[q]=
\frac{
e^{\ell_G[q]}O_G[q]+e^{\ell_R[q]}O_R[q]
}{
e^{\ell_G[q]}+e^{\ell_R[q]}
}.
\label{eq:attention_fusion}
\end{equation}
The scalar weights are broadcast over feature channels. Multiplying each branch output by its partition function recovers its unnormalized weighted value sum; adding these sums and dividing by $Z_G+Z_R$ yields attention over the union of the two key sets. Consequently, Eq.~\eqref{eq:attention_fusion} gives the same forward expression as full masked attention when the disjoint branches cover all permitted keys and use the same scores. The weights depend on the normalization mass of each branch for each query and head. The fused image features, together with the text and condition outputs, pass through the corresponding output projections and subsequent Transformer transformations.

\noindent\textbf{Stable blockwise computation.}
The global branch uses memory efficient scaled dot product attention. We compute its log normalizer $\ell_G$ using online log-sum-exp (OLSE)~\cite{milakov2018online}. For each query, OLSE combines the log-sum-exp values of successive key blocks by stable log-add-exp. All visual keys contribute, but their scores need not be stored simultaneously. The same procedure accommodates masked regional scores. Fusion uses weights proportional to $\exp(\ell_s-a)$, where $a=\max(\ell_G,\ell_R)$, preventing overflow. Empty regional rows contribute zero.

The two masks store $N_T(N_{\mathrm{ALL}}+N_I)$ entries, requiring $\mathcal O(N_TN_{\mathrm{ALL}})$ space. For query and key block sizes $b_q$ and $b_k$, the normalizer needs a score buffer of $\mathcal O(b_qb_k)$ per head, together with row statistics. Global visual interactions retain quadratic arithmetic in $N_I+N_C$; the reduction concerns mask and score storage. This organization preserves full visual context and regional access rules while making their joint evaluation feasible for long sequences.

\subsection{Training Objective and Generation}
\label{sec:training_objective}
We optimize ControlEarth using conditional flow matching~\cite{lipman2023flow}. Let $z_0=\mathcal E(x)$ denote the encoded training image, with $\mathcal E$ including the fixed latent normalization and packing operations. Given Gaussian noise $\epsilon$ of the same shape and a sampled noise level $\sigma\in[0,1]$, the interpolation and target velocity are
\begin{equation}
z_\sigma=(1-\sigma)z_0+\sigma\epsilon,
\qquad v^\star=\epsilon-z_0.
\label{eq:flow_path}
\end{equation}
Let $\mathcal Y$ collect the regional text, structural condition, layout masks, and spatial coordinates. Write $\hat v=v_\theta(z_\sigma,\sigma;\mathcal Y)$ for the predicted velocity and $\Omega_z$ for the spatial grid of the unpacked latent. We resample the layout $S$ onto $\Omega_z$ by nearest neighbor interpolation. At a location $i\in\Omega_z$, we set $w(i)=\lambda_{\mathrm{so}}$ if its label belongs to a designated small object category and $w(i)=1$ otherwise. With the target $v^\star$ from Eq.~\eqref{eq:flow_path}, the training objective is
\begin{equation}
\mathcal L_{\mathrm{FM}}=
\mathbb E_{(x,S),\epsilon,\sigma}\!\left[
\frac{1}{D_z}\sum_{i\in\Omega_z}
w(i)\,\bigl\|\hat v[i]-v^\star[i]\bigr\|_2^2
\right].
\label{eq:flow_objective}
\end{equation}
Here, the norm sums over latent channels and $D_z$ is the total number of scalar latent elements. Setting $\lambda_{\mathrm{so}}=1$ recovers uniform spatial weighting. Optimization updates the low rank parameters while keeping the base Transformer, text encoder, and VAE frozen. Training uses increasing image sizes to adapt the model to the target canvas.

At inference, a Gaussian latent is initialized on the complete target canvas and updated along a decreasing schedule $\sigma_0=1>\cdots>\sigma_K=0$. Starting from $\hat z_{\sigma_0}=\epsilon$, the Euler step is
\begin{equation}
\begin{aligned}
\hat z_{\sigma_{k+1}}&=\hat z_{\sigma_k}
+(\sigma_{k+1}-\sigma_k)\hat v_k,\\
\hat v_k&=v_\theta(\hat z_{\sigma_k},\sigma_k;\mathcal Y).
\end{aligned}
\label{eq:flow_sampling}
\end{equation}
The negative timestep increment integrates the velocity toward the clean endpoint. Conditioning inputs and their spatial coordinates remain fixed throughout sampling, while multimodal features are recomputed at each step. After the final update, inverse packing and normalization followed by VAE decoding reconstruct the generated image. The generation trajectory therefore covers the full target canvas throughout.

\begin{figure*}[!t]
    \centering
    \includegraphics[width=0.98\linewidth]{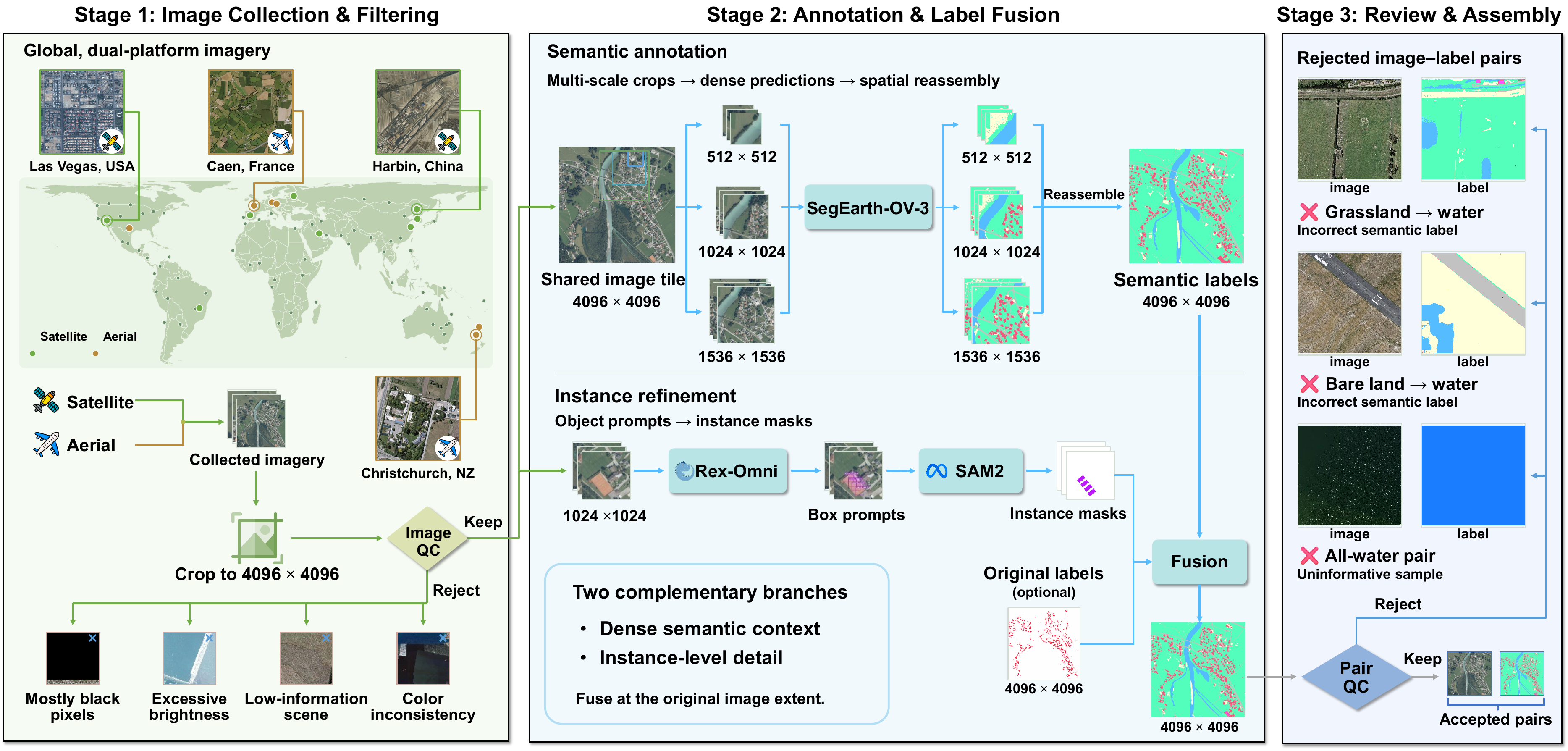}
    \caption{Overview of the data collection and annotation pipeline, which consists of three stages: (1) large-scale image collection and filtering; (2) pixel-level annotation of the images using SegEarth-OV-3 \cite{li2025segearth}, Rex-Omni \cite{jiang2026detect}, and SAM2 \cite{ravi2025sam}; (3) manual filtering and verification of the generated labels. QC means quality control.}
    \label{data_annotation_pipeline}
\end{figure*}

\section{ControlEarth-4K Dataset}
We construct the largest 4K-level large-format EO dataset with pixel-level annotations. Section~\ref{motivation} elaborates on its uniqueness and necessity, followed by the data collection and annotation pipeline in Section~\ref{pipeline}, and a comparison with existing Earth observation image generation datasets in Section~\ref{statistics}.

\subsection{Motivation and Design Principles}
\label{motivation}

\subsubsection{Uniqueness}

\begin{figure}[t]
    \centering
    \includegraphics[width=\columnwidth]{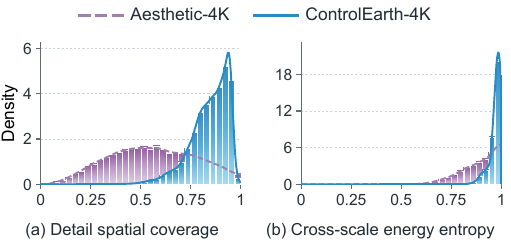}
    \caption{Distributions of (a) detail spatial coverage and
    (b) cross-scale energy entropy in Aesthetic-4K~\cite{zhang2025diffusion4k}
    and ControlEarth-4K.}
    \label{fig:natural_images_and_RS_images}
\end{figure}

\noindent \textbf{Compared with 4K Natural Image Generation.}
Natural images and EO imagery differ in both resolution-driven information gain and the spatial properties of scene structures. For natural images with a fixed field of view, increasing resolution primarily enriches perceptual details, such as edges and textures, while the underlying scene composition remains unchanged. For EO images, enlarging the image at a fixed ground sampling distance additionally expands geographic coverage, potentially introducing more land-cover categories, objects, and spatial relationships. Generating such images therefore requires preserving fine details throughout the scene alongside coherent geographic layouts. To characterize the spatial distribution of these details, we define \emph{detail spatial coverage}:


\begin{equation}
C_{\mathrm{detail}}
=\exp\!\left(-\sum_i e_i\log\frac{e_i}{a_i}\right),
\label{eq:detail_spatial_coverage}
\end{equation}
where $e_i$ is the fraction of total residual energy within patch $i$, computed from the image residual $x-\operatorname{Up}(\operatorname{Down}_4(x))$, and $a_i$ is the patch's fraction of image area. Downsampling reduces each spatial dimension by four, and upsampling restores the original dimensions; the residual thus captures details lost during this process. Values approaching one indicate that residual energy is broadly and approximately uniformly distributed across the image, whereas lower values indicate concentration in limited regions. Fig.~\ref{fig:natural_images_and_RS_images}(a) shows that ControlEarth-4K shifts toward higher coverage than Aesthetic-4K~\cite{zhang2025diffusion4k}, indicating that high-resolution details are distributed more pervasively across remote sensing scenes.

Overhead scenes often contain vehicles and trees alongside extensive agricultural fields and urban areas. We define cross-scale energy entropy to measure how image energy is distributed across spatial scales:
\begin{equation}
\begin{aligned}
E_s &= \operatorname{mean}\!\left[(G_s*y-G_{2s}*y)^2\right],\\
H_{\mathrm{scale}}
&=-\frac{\sum_s \alpha_s\log\alpha_s}{\log L},
\qquad
\alpha_s=\frac{E_s}{\sum_t E_t},
\end{aligned}
\label{eq:cross_scale_energy_entropy}
\end{equation}
where $y$ is the luminance of $x$, $G_s$ is a Gaussian kernel with standard deviation $s$, and $L$ is the number of evaluated scales. The Gaussian difference isolates structures within a spatial frequency band, and $E_s$ measures their response energy. Higher entropy indicates a more balanced energy distribution across scales, while lower entropy indicates dominance by a few scales. In Fig.~\ref{fig:natural_images_and_RS_images}(b), the distribution for ControlEarth-4K is shifted toward higher entropy than that for Aesthetic-4K.

\noindent \textbf{Compared with Small-Scale Earth Observation Image Generation.} A crop of $256\times256$ or $512\times512$ pixels can cut a road or river at the image boundary. At the same ground sampling distance, a 4K image captures a longer stretch together with the surrounding land cover. Its semantic map places individual objects within this wider context, for example where a dense urban area gives way to vegetation, bare land or water.

\subsubsection{Necessity}

Training a generator at this scale requires both a complete scene and a semantic map of the same extent. The image supplies the appearance of each region, while the map records its boundaries and the positions of small objects. The same layout can then provide supervision for images synthesized for downstream tasks.

Table~\ref{dataset comparison} contrasts the available forms of supervision. MetaEarth~\cite{yu2024metaearth}, Git-10M~\cite{liu2025text2earth}, and EarthMM~\cite{yu2026metaearth} pair imagery with information such as metadata or captions. In perception datasets such as fMoW~\cite{christie2018functional} and DOTA~\cite{xia2018dota}, annotations localize or identify objects of interest. ControlEarth-4K pairs 161,012 images of $4096\times4096$ pixels with dense semantic maps at ground sampling distances ranging from $0.05$ to $1.5$~m.

\begin{table*}[t]
    \centering
    \caption{The composition of the curated dataset. Image Num represents the total number of unprocessed images in the original datasets, while Processed Image Num indicates the total number of images after cropping and filtering.}
    \label{dataset_composition}
    \resizebox{\textwidth}{!}{
    \begin{tabular}{cccccccc}
    \toprule
    Dataset & Image Source & Geographic Distribution & Spatial Resolution & Image Size & Image Num & Annotation Type & Processed Image Num \\
    \midrule
    iSAID~\cite{zamir2019isaid} & Google Earth, GF-2, JL-1 & Global & 0.15m-1.5m & 346$\times$421-5,014$\times$12,029 & 1,869 & Instance Segmentation & 230 \\
    Potsdam~\cite{rottensteiner2012isprs} & Aerial Imagery & Potsdam, Germany & 0.05m & 6,000$\times$6,000 & 24 & Semantic Segmentation & 152 \\
    GLH-water~\cite{li2024glh} & Google Earth & Global & 0.3m & 12,800$\times$12,800 & 250 & Water Segmentation & 7,443 \\
    LandCoverAI~\cite{boguszewski2021landcover} & Aerial Imagery & Poland & 0.25m, 0.5m & 4,200$\times$4,700-9,000$\times$9,500 & 41 & Semantic Segmentation & 540 \\
    AIRS~\cite{huang2019automatic} & Aerial Imagery & Christchurch, New Zealand & 0.075m & 10,000$\times$10,000 & 1,047 & Building Segmentation & 12,194 \\
    MiniFrance~\cite{castillo2022semi} & Aerial Imagery & France & 0.5m & 10,000$\times$10,000 & 5,879 & Semantic Segmentation & 94,064 \\
    WHU Building~\cite{ji2018fully} & Aerial Imagery & Christchurch, New Zealand & 0.3m & 32,507$\times$15,354 & 1 & Building Segmentation & 7,450 \\
    SpaceNet\_1~\cite{van2018spacenet} & WorldView-2 & Rio de Janeiro, Brazil & 0.5m & 19,584$\times$19,584 & 51 & Building Segmentation & 1,102 \\
    InriaAerialImageLabeling~\cite{maggiori2017can} & Aerial Imagery & Global & 0.3m & 5,000$\times$5,000 & 180 & Building Segmentation & 720 \\
    HRSCD~\cite{daudt2019multitask} & Aerial Imagery & Rennes and Caen, France & 0.5m & 10,000$\times$10,000 & 582 & Change Detection & 9,296 \\
    SpaceNet\_2~\cite{van2018spacenet} & WorldView-3 & Las Vegas, USA & 0.3m & 8,192$\times$8,192 & 51 & Segmentation & 360 \\
    GLH-Bridge~\cite{li2024learning} & Google Earth, Mapbox & Global & 0.3m-1m & 2,048$\times$2,048-16,384$\times$16,384 & 6,000 & Bridge Detection & 18,243 \\
    STAR~\cite{li2025star} & Google Earth & Global & 0.15m-1m & 512$\times$768-27,860$\times$31,096 & 1,009 & Object Detection & 8,977 \\
    FAIR1M~\cite{sun2022fair1m} & Gaofen, Google Earth & Global & 0.3m-0.8m & 1,000$\times$1,000-10,000$\times$10,000 & 15,266 & Object Detection & 241 \\
    \bottomrule
    \end{tabular}}
\end{table*} 
\begin{table}[t!]
    \centering
    \renewcommand{\arraystretch}{1.2}
    \caption{Comparison between ControlEarth-4k and other related dataset. The {\color{white!50!black}gray} rendering denotes the natural image dataset. 4k$^{\star}$ indicates that the majority of images have resolutions of at least 3840$\times$2160 without artificial upscaling.}
    \resizebox{1.0\linewidth}{!}{
    \begin{tabular}{c|ccccc}
    \toprule
        Dataset & Image Num & Image Size & Spatial Resolution & Global-scale & Annotation Type \\
        \midrule[1pt]
        {\color{white!50!black}Aesthetic-4K}~\cite{zhang2025diffusion4k} & {\color{white!50!black}14,796} & {\color{white!50!black}2,000$\times$1,227-12,668$\times$16,240} & {\color{white!50!black}-} & {\color{white!50!black}-} & {\color{white!50!black}Image-level} \\
        {\color{white!50!black}4KLSDB}~\cite{zhu20264klsdb} & {\color{white!50!black}133,468} & {\color{white!50!black}4k$^{\star}$} & {\color{white!50!black}-} & {\color{white!50!black}-} & {\color{white!50!black}Image-level} \\
       \midrule[1pt]
       fMoW~\cite{christie2018functional} & 1,047,691 & 74$\times$58-16,184$\times$16,288 & 0.31m-1.60m & \ding{51} & Image-level \\
       Million-AID~\cite{long2021creating} & 1M & 256$\times$256, 512$\times$512 & 0.5m-153m & \ding{51} & Image-level \\
       RSICD~\cite{lu2017exploring} & 10,921 & 224$\times$224 & - & \ding{55} & Image-level \\
       RST2I-110K~\cite{zhang2026any2rsi} & 115,000 & 512$\times$512 & - & - & Image-level \\
       Git-10M~\cite{liu2025text2earth} & 10M & 256$\times$256 & 0.5m-128m & \ding{51} & Image-level \\
       RST-1M~\cite{chen2026any2any} & 1,175,000 & \makecell{128$\times$128, 256$\times$256, \\ 512$\times$512} & - & \ding{51} & Image-level \\
       EarthMM~\cite{yu2026metaearth} & 2.8M & 256$\times$256 & 0.5m-10m & \ding{51} & Image-level \\
       DIOR~\cite{li2020object} & 23,463 & 800$\times$800 & 0.5m-30m & \ding{51} & Region-level \\
       DOTA~\cite{xia2018dota} & 14,074 & 800-20,000 & 0.1m-4.5m & - & Region-level \\ 
       \midrule
       \rowcolor{black!6}
       ControlEarth-4k & 161,012 & 4096$\times$4096 & 0.05m-1.5m & \ding{51} & Pixel-level \\
       \bottomrule[1pt]
    
    \end{tabular}}
    \label{dataset comparison}
\end{table}

\subsection{Data Collection and Annotation}
\label{pipeline}

Fig.~\ref{data_annotation_pipeline} shows how we collect 4K images, annotate them, and review the resulting masks.

\noindent \textbf{Stage 1: Image Collection \& Filtering.} 
As detailed in Table~\ref{dataset_composition}, we initially gathered diverse public EO datasets. This collection features both aerial and satellite imagery, combined with broad geographic coverage and comprehensive multi-level annotations. All collected images were uniformly processed into $4096 \times 4096$ patches using a sliding window method. Domain experts excluded patches with excessive black pixels, extreme brightness, low information entropy, or severe color distortion (Fig.~\ref{data_annotation_pipeline}).

\noindent \textbf{Stage 2: Annotation \& Label Fusion.} We obtain the initial semantic map by applying SegEarth-OV-3~\cite{li2025segearth} in sliding windows at three scales (Fig.~\ref{data_annotation_pipeline}, center). Each $4096 \times 4096$ image is processed using crop sizes of $512$, $1024$, and $1536$ pixels, with corresponding strides of $256$, $512$, and $768$ pixels. At each scale, overlapping window predictions are projected onto the original image grid and blended using a two-dimensional Hann window. The resulting score maps are fused by weighted averaging:
\begin{equation}
    \overline{\mathbf{f}}(\mathbf{u})
    =
    \frac{\sum_{s=1}^{3} w_s \mathbf{f}^{(s)}(\mathbf{u})}
         {\sum_{s=1}^{3} w_s},
    \qquad
    (w_1,w_2,w_3)=(0.3,0.3,0.4),
\end{equation}
where $\mathbf{f}^{(s)}(\mathbf{u})$ is the vector of prompt scores at pixel $\mathbf{u}=(u,v)$ and scale $s$. Scores from synonymous prompts are subsequently aggregated within each semantic class, and the class with the highest score is assigned to each pixel, yielding the initial annotation $Y_{\mathrm{OV3}}$.

To complement the initial annotations, we utilize Rex-Omni~\cite{jiang2026detect} and SAM2~\cite{ravi2025sam}, as our evaluations show they outperform alternatives like LAE-DINO~\cite{pan2025locate} for open-vocabulary detection and SAM~\cite{kirillov2023segment} or SAM3~\cite{carion2026sam} for box-prompted segmentation on remote sensing imagery. Each image is partitioned into $16$ non-overlapping $1024 \times 1024$ tiles, on which Rex-Omni detects baseball diamonds, basketball courts, tennis courts, and storage tanks. Within each tile, detection boxes belonging to the same category are jointly supplied to SAM2 as positive visual prompts. SAM2 predictions are filtered using a confidence threshold of $0.5$ and restored to the original tile resolution. Instance masks of the same category are merged, and the tile-level results are mapped back to the original image coordinates to construct a complementary semantic annotation $Y_{\mathrm{SAM2}}$.

Finally, SAM2 foreground predictions overwrite the corresponding regions in the initial annotation:
\begin{equation}
    \widehat{Y}(\mathbf{u})
    =
    \begin{cases}
        Y_{\mathrm{SAM2}}(\mathbf{u}),
        & \mathbf{u} \in \Omega_{\mathrm{SAM2}}, \\[2pt]
        Y_{\mathrm{OV3}}(\mathbf{u}),
        & \text{otherwise},
    \end{cases}
\end{equation}
where $\Omega_{\mathrm{SAM2}}$ denotes the union of foreground regions predicted by SAM2. Pixels that remain assigned to background and correspond to pure-black or pure-white pixels in the input image are relabeled as unlabeled to account for invalid image regions. The final annotations are saved as RGB semantic masks at the original image resolution.

The annotation pipeline took approximately 15 days to complete using eight NVIDIA H100 GPUs, each with 80 GB of memory.

\noindent \textbf{Stage 3: Review \& Assembly.} Domain experts reviewed the automatically generated masks and removed samples with substantial labeling errors or uninformative content (Fig.~\ref{data_annotation_pipeline}, right). They discarded patches in which grassland or bare land was labeled as water, as well as patches entirely covered by water.

\begin{figure}[t]
    \centering
    \includegraphics[width=\columnwidth]{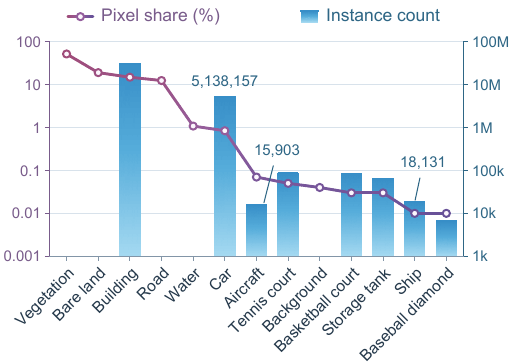}
    \caption{Class statistics for ControlEarth-4K. The purple line shows the share of labeled pixels, and the blue bars show instance counts for eight object classes.}
    \label{fig:simg_pair}
\end{figure}

\subsection{Dataset Statistics and Comparison}
\label{statistics}

The ControlEarth-4K collection is designed for native large-format Earth observation generation, where each sample is paired with a dense pixel-level semantic mask at the same spatial extent. As the purple line in Fig.~\ref{fig:simg_pair} illustrates, the share of labeled pixels varies widely across classes. Vegetation, bare land, buildings, and roads dominate, accounting for $51.64\%$, $18.99\%$, $14.84\%$, and $12.44\%$ of the labeled pixels, respectively. Together, all remaining object categories account for less than $3\%$ of the labeled pixels, with cars reaching $0.84\%$. This distribution reflects the coexistence of large-area land-cover regions and spatially sparse fine-grained objects within the same $4096\times4096$ canvas.

The complementary instance statistics, represented by the blue bars in the same figure, reveal a similarly long-tailed structure in object occurrence. Buildings yield the highest instance count, reaching $30{,}542{,}080$. Among the three small-object categories of interest, cars, aircraft, and ships account for $5{,}138{,}157$, $15{,}903$, and $18{,}131$ instances, respectively. Pixel proportions therefore characterize regional coverage, whereas instance counts characterize object multiplicity. Taken together, the two distributions indicate that ControlEarth-4K contains both dominant regional structures and frequent small objects, together with relatively rare categories that broaden the semantic and spatial diversity of the dataset.

Table~\ref{dataset comparison} compares ControlEarth-4K with related natural-image and EO datasets. Aesthetic-4K and 4KLSDB provide 4K-scale natural images with image-level captions, while many EO datasets rely on smaller image patches and image-level captions, classification labels, or paired metadata. DIOR and DOTA provide region-level bounding-box annotations but do not supply dense semantic masks over a complete 4K canvas. In contrast, ControlEarth-4K combines $4096\times4096$ images, a spatial-resolution range of $0.05$--$1.5\,\mathrm{m}$, global-scale coverage, and pixel-level semantic segmentation masks. This combination provides large spatial context together with dense structural supervision for controllable EO image generation.

\section{Experiments}
We evaluate ControlEarth through comparisons of image generation quality and downstream data augmentation. The generation benchmark examines fidelity to real images and adherence to semantic layouts, while the downstream experiments assess the utility of synthetic training data across tasks and data settings.

\subsection{Experimental Setup}
\label{sec:experimental_setup}
We adapted FLUX.2-4B with LoRA on ControlEarth-4K dataset. The three stages used square images with side lengths of 1024, 2048, and 4096 pixels and ran for 24,000, 12,000, and 6,000 training steps, respectively. We enabled MERHA only in the final stage. For evaluation, ControlEarth used 32 sampling steps and a guidance scale of 3.5. We enabled condition token selection and used a regional temperature of $1.0$. The small object loss weight in Eq.~\eqref{eq:flow_objective} was $\lambda_{\mathrm{so}}=2$. All experiments were conducted on eight NVIDIA H200 GPUs. 

\subsubsection{Training and testing data}
To validate the effectiveness of the overall framework while reducing training time and cost, we conduct all direct 4K generation experiments reported in this paper on ControlEarth-4K-Core. This subset is drawn exclusively from the training splits of AIRS, HRSCD, Inria Aerial Image Labeling, iSAID, LandCoverAI, Potsdam, SpaceNet\_1, SpaceNet\_2, and WHU-Building. We expect training on the full ControlEarth-4K dataset to further improve performance. For evaluation, we collect 100 images from the validation or test splits of iSAID, WHU-Building, and FAIR1M. FAIR1M is excluded from training, enabling evaluation of zero-shot generation on an unseen data source.

\subsubsection{Evaluation and Compared Methods}
The main comparison includes 26 methods, organized into closed-source API models, open-source pretrained models, and open models with supervised fine-tuning (SFT) on ControlEarth-4K. In the model names, CN denotes ControlNet. An asterisk identifies methods that directly generate native $4096\times4096$ images, as specified in the comparison. Notably, five baselines fine-tuned on ControlEarth-4K (Uni-ControlNet, CRS-Diff, OF-Diff, Text2Earth + CN, and Seg2Any) support native outputs of at most $1024\times1024$ pixels in our setup. For these methods, we evaluated patches generated directly at $512\times512$ or $1024\times1024$ pixels without first enlarging them to 4K. For the remaining baselines without native 4K output, we resized their outputs to $4096\times4096$ using Lanczos interpolation before evaluation.

\begin{figure*}[!t]
    \centering
    \includegraphics[width=\textwidth,pagebox=cropbox]{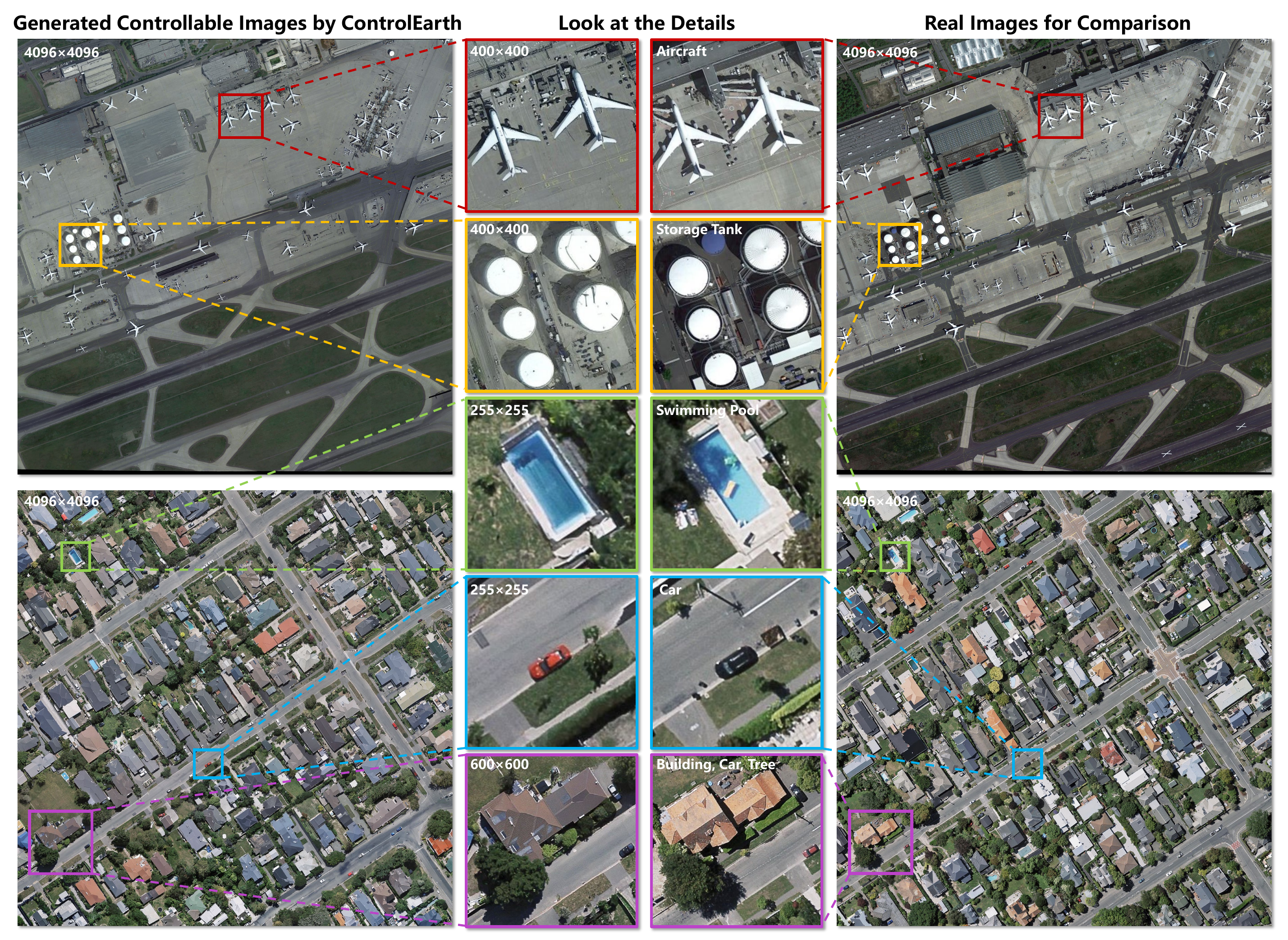}
    \caption{Complete $4096\times4096$ images generated by ControlEarth (left) and real references (right). Five pairs of enlarged regions compare aircraft and storage tanks ($400\times400$ crops), a swimming pool and a car ($255\times255$ crops), and buildings with surrounding cars and trees ($600\times600$ crops). Colored boxes and dashed lines identify corresponding regions, allowing both scene organization and local semantic detail to be inspected.}
    \label{fig:ours_vs_real}
\end{figure*}

\subsubsection{Evaluation Metrics and Protocols}
\label{sec:evaluation_metrics}

We evaluate 12 metrics across seven dimensions. For distribution fidelity, we compare collections of $512\times512$ patches using FID and KID, with KID reported without rescaling. We compute PSNR (pixel fidelity) and SSIM (structural fidelity) on paired full images. Paired patches provide the second structural measure, FSIM, and the perceptual measures LPIPS and DISTS. For semantic fidelity, CLIP-I compares image embeddings on paired patches, while mIoU measures agreement with the input layout. TFR and DDR assess texture and information fidelity, and SO-mIoU evaluates fidelity for small object classes.

To measure adherence to the input layout, we train a SegFormer-B2~\cite{xie2021segformer} on 6,400 real image patches and their semantic labels. We apply the trained segmenter to each generated patch and compare its prediction with the prescribed layout. For each class, IoU is the intersection of the predicted and prescribed regions divided by their union. Averaging IoU across evaluated classes gives mIoU; higher values indicate closer agreement in category and location. SO-mIoU averages the same scores over ship, car, and aircraft. Both metrics are reported as percentages.

We introduce the Texture Fidelity Ratio (TFR) to measure local contrast at the evaluation pixel scale. We divide $512\times512$ patches into $64\times64$ blocks and quantize intensity to 64 gray levels. For a block $b$, let $P^{b}_{d,\theta}(i,j)$ denote the normalized gray level co-occurrence matrix~\cite{haralick1973textural} for distance $d\in\{1,2,3,4\}$ pixels and direction $\theta\in\{0^\circ,45^\circ,90^\circ,135^\circ\}$. We average contrast over these offsets and compare the two collections:
\begin{equation}
\begin{aligned}
t(b) &= \frac{1}{16}\sum_{d,\theta}\sum_{i,j=0}^{63}(i-j)^2P^{b}_{d,\theta}(i,j),\\
\mathrm{TFR} &= \frac{\langle t\rangle_{\mathrm{gen}}}{\langle t\rangle_{\mathrm{real}}}.
\end{aligned}
\label{eq:tfr_eval}
\end{equation}
Here the brackets denote the mean over blocks in each collection. A ratio below one indicates weaker local contrast in the generated images; a ratio above one indicates stronger contrast.

The Detail Density Ratio (DDR) compares the JPEG compressibility of the full 4K image as an inverse proxy for detail density. We encode each image $x$ as JPEG at quality 95. Let $B_{\mathrm{raw}}(x)$ and $B_{95}(x)$ denote the uncompressed pixel bytes and the encoded bytes, respectively. We first compute the per-image compression ratio, then compare the means over complete images:
\begin{equation}
\begin{aligned}
c(x) &= \frac{B_{\mathrm{raw}}(x)}{B_{95}(x)},\\
\mathrm{DDR} &= \frac{\langle c\rangle_{\mathrm{gen}}}{\langle c\rangle_{\mathrm{real}}}.
\end{aligned}
\label{eq:ddr_eval}
\end{equation}
A DDR above one indicates greater average compressibility for generated images, as often occurs with smoother content; a value below one indicates denser high-frequency detail than real imagery.

Lower FID, KID, LPIPS, and DISTS are better; higher PSNR, SSIM, FSIM, CLIP-I, mIoU, and SO-mIoU are better. We rank TFR and DDR by absolute deviation from one. 

\begin{table*}[!t]
\centering
\caption{Comparison of ControlEarth with 26 baselines for controllable Earth observation image generation. The 12 metrics assess image fidelity and agreement with the input semantic layout. Boldface and underlining mark the best and second-best distinct scores for each metric, respectively. \textbf{*} : the marked method supports direct generation of $4096\times4096$ images.}
\label{tab:main_generation}
\begingroup
\footnotesize
\setlength{\tabcolsep}{2.0pt}
\renewcommand{\arraystretch}{1.18}
\setlength{\arrayrulewidth}{0.25pt}
\resizebox{\dimexpr\textwidth-1pt\relax}{!}{%
\begin{tabular}{@{}cc|cc|c|cc|cc|cc|cc|c@{}}
\toprule
Type & Model & FID$\downarrow$ & KID$\downarrow$ & PSNR$\uparrow$ &
SSIM$\uparrow$ & FSIM$\uparrow$ &
LPIPS$\downarrow$ & DISTS$\downarrow$ & CLIP-I$\uparrow$ & mIoU$\uparrow$ &
TFR$\to 1$ & DDR$\to 1$ & SO-mIoU$\uparrow$ \\
\midrule
\multirow{13}{*}{\makecell[c]{Closed-source\\API models}}
 & FLUX.2-Max~\cite{bflFlux2Max} & 98.22 & 0.071 & 12.25 & 0.236 & 0.597 & 0.626 & 0.321 & 0.796 & 27.16 & 1.073 & 0.850 & 12.95 \\
 & FLUX.3-image\textsuperscript{*}~\cite{bflFlux3Image} & 73.67 & 0.047 & 12.26 & 0.202 & 0.572 & 0.667 & 0.343 & 0.797 & 38.17 & 1.944 & 0.575 & 9.35 \\
 & Vidu Q2~\cite{viduQ2Image} & 113.05 & 0.084 & 10.24 & 0.312 & 0.570 & 0.678 & 0.367 & 0.791 & 19.25 & 0.612 & 1.226 & 8.19 \\
 & Seedream 4.5\textsuperscript{*}~\cite{seedream45} & 70.44 & 0.043 & 10.92 & 0.300 & 0.579 & 0.665 & 0.343 & 0.790 & 18.07 & 0.588 & 1.090 & 10.59 \\
 & Seedream 5.0\textsuperscript{*}~\cite{seedream50api} & 65.90 & 0.040 & 10.89 & 0.291 & 0.582 & 0.679 & 0.357 & 0.790 & 17.26 & 0.680 & 1.084 & 3.26 \\
 & Nano Banana~\cite{googleNanoBanana} & 127.85 & 0.106 & 11.96 & 0.319 & 0.593 & 0.742 & 0.365 & 0.798 & 16.70 & \textemdash & \textemdash & 3.36 \\
 & Nano Banana 2\textsuperscript{*}~\cite{googleNanoBanana2} & 68.26 & 0.045 & 11.94 & \underline{0.323} & 0.580 & 0.613 & 0.302 & 0.820 & 33.94 & 0.938 & 0.839 & 22.41 \\
 & Nano Banana Pro\textsuperscript{*}~\cite{googleNanoBananaPro} & 72.26 & 0.049 & 11.61 & 0.301 & 0.572 & 0.623 & 0.304 & 0.813 & 31.10 & 1.061 & 0.816 & 15.84 \\
 & Nano Banana 2.1\textsuperscript{*}~\cite{googleNanoBanana21} & 66.64 & 0.044 & 12.06 & 0.311 & 0.584 & 0.609 & 0.294 & 0.828 & 37.74 & 0.932 & 0.835 & 22.81 \\
 & GPT-Image-1.5~\cite{openaiImage15} & 92.70 & 0.074 & 11.34 & 0.273 & 0.563 & 0.803 & 0.382 & 0.807 & 11.67 & \textemdash & \textemdash & 1.72 \\
 & GPT-Image-2~\cite{openaiImage2} & 75.24 & 0.052 & 12.62 & 0.299 & 0.604 & 0.574 & 0.292 & 0.833 & 31.34 & 0.781 & 0.886 & \underline{32.27} \\
 & GPT-Image-2.5-F~\cite{openaiImage25Flare} & 97.52 & 0.073 & 12.62 & 0.295 & 0.592 & 0.602 & 0.299 & 0.828 & 26.60 & 0.817 & 0.850 & 24.13 \\
 & GPT-Image-2.5-S~\cite{openaiImage25Sunburst} & 84.10 & 0.063 & 13.05 & 0.301 & 0.604 & 0.567 & 0.283 & 0.845 & \underline{38.69} & \textbf{0.945} & 0.859 & 31.56 \\
\midrule
\multirow{7}{*}{\makecell[c]{Open-source\\pretrained\\models}}
 & SenseNova-U1\textsuperscript{*}~\cite{diao2026sensenovau1} & 132.96 & 0.110 & 11.25 & 0.210 & 0.545 & 0.709 & 0.432 & 0.768 & 9.90 & 1.350 & 0.760 & 0.43 \\
 & SenseNova-U1.5\textsuperscript{*}~\cite{diao2026sensenovau15} & 105.78 & 0.076 & 11.59 & 0.235 & 0.538 & 0.679 & 0.397 & 0.787 & 13.21 & 1.785 & 0.875 & 3.95 \\
 & DreamOmni~\cite{xia2025dreamomni} & 310.49 & 0.319 & 12.29 & 0.276 & 0.598 & 0.777 & 0.544 & 0.742 & 32.17 & \textemdash & \textemdash & 11.33 \\
 & FLUX.2-dev~\cite{bflFlux2Dev} & 155.75 & 0.123 & 11.48 & 0.279 & 0.616 & 0.727 & 0.438 & 0.781 & 17.15 & 0.267 & 1.155 & 1.85 \\
 & FLUX.2-Klein-9B~\cite{bflKlein9B} & 98.06 & 0.078 & \underline{13.28} & 0.319 & 0.596 & 0.621 & 0.321 & 0.819 & 17.93 & 0.463 & \underline{1.044} & 8.53 \\
 & FLUX.2-Klein-4B~\cite{bflKlein4B} & 106.93 & 0.083 & 12.16 & 0.247 & 0.590 & 0.621 & 0.352 & 0.811 & 15.72 & 0.873 & 0.895 & 4.32 \\
 & Qwen-Edit-2511~\cite{qwen2025edit2511} & 84.75 & 0.053 & 10.71 & 0.267 & 0.549 & 0.775 & 0.413 & 0.777 & 5.87 & 0.579 & 1.206 & 0.92 \\
\midrule
\multirow{6}{*}{\makecell[c]{Open models\\+ SFT on\\ControlEarth-4K}}
 & Uni-ControlNet~\cite{zhao2023unicontrolnet} & 47.79 & 0.043 & 13.27 & 0.302 & 0.615 & 0.593 & 0.281 & 0.811 & 31.17 & \textemdash & \textemdash & 17.63 \\
 & CRS-Diff~\cite{tang2024crsdiff} & 45.17 & 0.041 & 13.21 & 0.299 & 0.611 & 0.593 & 0.280 & \underline{0.881} & 35.72 & \textemdash & \textemdash & 20.67 \\
 & OF-Diff~\cite{ye2026ofdiff} & 35.21 & 0.020 & 12.97 & 0.315 & 0.617 & 0.582 & 0.276 & 0.765 & 37.26 & \textemdash & \textemdash & 22.75 \\
 & Text2Earth + CN~\cite{liu2025text2earth} & 102.05 & 0.083 & 12.69 & 0.268 & 0.564 & 0.638 & 0.379 & 0.771 & 6.75 & \textemdash & \textemdash & 0.37 \\
 & Seg2Any~\cite{li2025seg2any} & \underline{34.41} & \underline{0.017} & 13.02 & 0.297 & \underline{0.625} & \underline{0.533} & \underline{0.248} & \textbf{0.895} & 38.27 & \textemdash & \textemdash & 29.22 \\
 & Diffusion-4K\textsuperscript{*} + CN~\cite{zhang2025diffusion4k} & 149.47 & 0.116 & 10.88 & \textbf{0.349} & 0.588 & 0.597 & 0.343 & 0.785 & 22.96 & 1.075 & 1.359 & 19.25 \\
\midrule
\rowcolor{black!6}
Ours & \textbf{ControlEarth\textsuperscript{*}} & \textbf{20.85} & \textbf{0.005} & \textbf{14.08} & 0.322 & \textbf{0.629} & \textbf{0.509} & \textbf{0.231} & \textbf{0.895} & \textbf{43.36} & \underline{0.941} & \textbf{1.019} & \textbf{35.77} \\
\bottomrule
\end{tabular}}
\endgroup
\end{table*}

\begin{table}[!t]
\centering
\caption{Image fidelity, layout consistency, and downstream detection on DIOR.}
\label{tab:dior_generator_comparison}
\begingroup
\footnotesize
\setlength{\tabcolsep}{1.5pt}
\renewcommand{\arraystretch}{1.15}
\begin{tabular*}{\columnwidth}{@{\extracolsep{\fill}}lcccccc@{}}
\toprule
Method & FID$\downarrow$ & KID$\downarrow$ & CMMD$\downarrow$ & CAS$\uparrow$ & YOLOScore$\uparrow$ & $\mathrm{mAP}_{50}\uparrow$ \\
\midrule
LayoutDiff~\cite{zheng2023layoutdiffusion} & 37.60 & 0.015 & 0.447 & 70.32 & 7.01 & 52.14 \\
AeroGen~\cite{tang2025aerogen} & 27.78 & 0.013 & 0.563 & 81.69 & 55.38 & 53.37 \\
CC-Diff~\cite{zhang2024ccdiff} & 49.62 & 0.024 & 0.685 & \underline{82.61} & 42.17 & 53.48 \\
OF-Diff~\cite{ye2026ofdiff} & \underline{24.92} & \underline{0.011} & \underline{0.312} & 82.55 & \textbf{58.99} & \underline{54.44} \\
\midrule
ControlEarth & \textbf{18.79} & \textbf{0.009} & \textbf{0.305} & \textbf{82.77} & \underline{57.63} & \textbf{55.27} \\
\bottomrule
\end{tabular*}
\endgroup
\end{table}

\begin{table}[!t]
\centering
\caption{Image fidelity, accuracy, and downstream segmentation on LoveDA. }
\label{tab:loveda_generator_comparison}
\begingroup
\footnotesize
\setlength{\tabcolsep}{1.5pt}
\renewcommand{\arraystretch}{1.15}
\begin{tabular*}{\columnwidth}{@{\extracolsep{\fill}}lcccccc@{}}
\toprule
Method & FID$\downarrow$ & KID$\downarrow$ & CMMD$\downarrow$ & OA$\uparrow$ & mAcc$\uparrow$ & mIoU$\uparrow$ \\
\midrule
ControlNet~\cite{zhang2023controlnet} & 41.29 & 0.023 & 0.593 & 75.39 & 76.88 & 61.70 \\
Uni-ControlNet~\cite{zhao2023unicontrolnet} & 39.67 & 0.021 & 0.582 & 77.26 & 77.05 & 63.25 \\
CRS-Diff~\cite{tang2024crsdiff} & \underline{36.29} & \underline{0.017} & \underline{0.506} & \underline{78.82} & 78.59 & 64.11 \\
TODSynth~\cite{yang2026todsynth} & 37.51 & 0.018 & 0.537 & 78.56 & \underline{79.17} & \underline{64.55} \\
\midrule
ControlEarth & \textbf{33.26} & \textbf{0.015} & \textbf{0.482} & \textbf{79.92} & \textbf{79.85} & \textbf{65.27} \\
\bottomrule
\end{tabular*}
\endgroup
\end{table}

\begin{figure*}[!t]
    \centering
    \includegraphics[width=\textwidth,pagebox=cropbox]{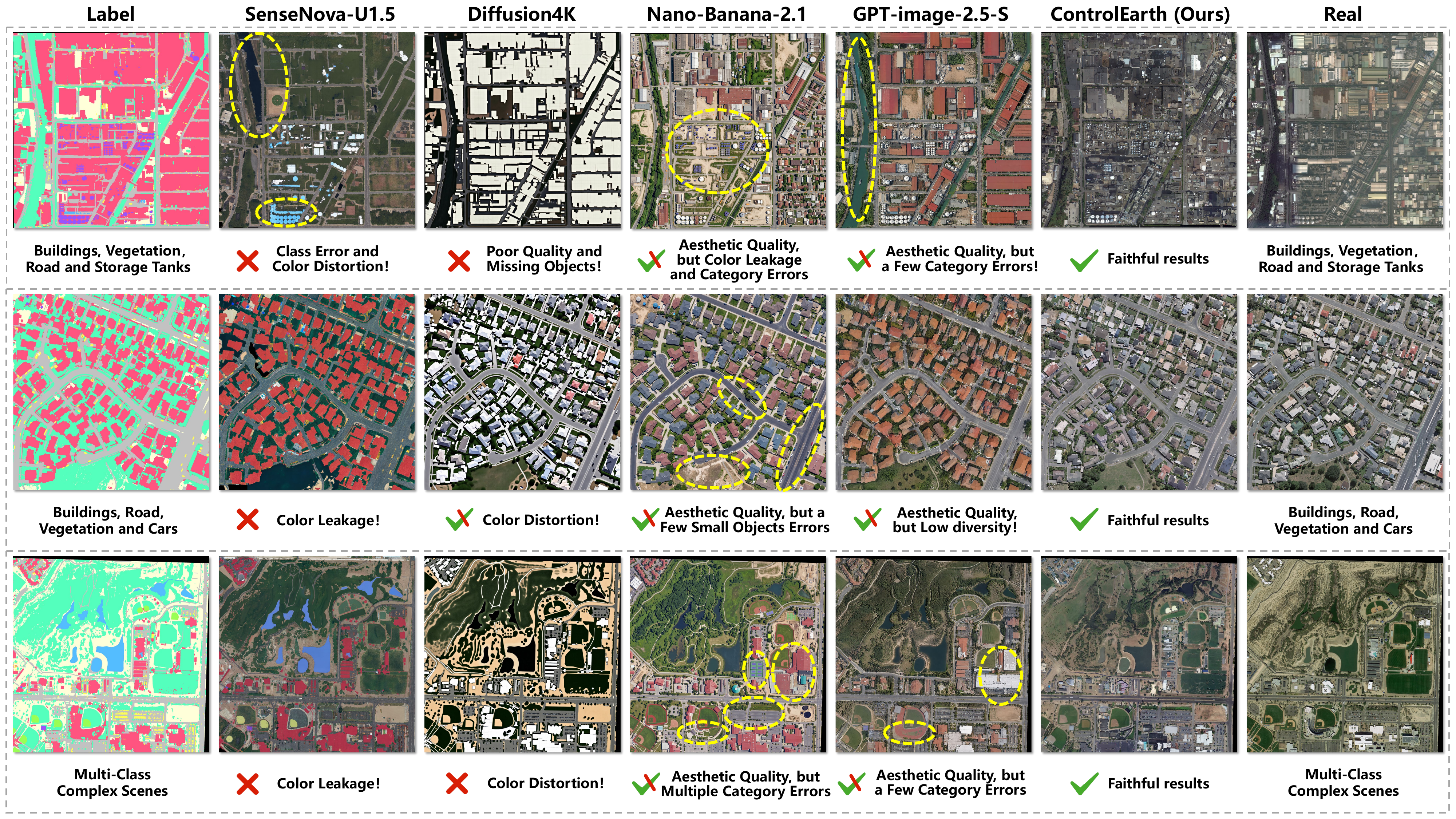}
    \caption{Qualitative comparison under the semantic layouts in the leftmost column. The three rows show an industrial area, a residential area, and a scene with multiple land cover categories. Real references appear on the right. The annotated examples expose label color leakage, category errors, missing objects, and distorted appearance in competing outputs. ControlEarth more faithfully preserves the prescribed spatial organization while producing textures characteristic of the corresponding RS scenes.}
    \label{fig:ours_vs_others}
\end{figure*}

\subsection{Main Comparison on 4K Image Generation}
\label{sec:main_generation}
Table~\ref{tab:main_generation} compares ControlEarth with 26 methods across seven evaluation dimensions.
ControlEarth achieves the best result on 10 of 12 metrics, including a tie in CLIP-I. Its FID of 20.85 is 39.4\% lower than the strongest baseline, Seg2Any, while its mIoU of 43.36\% exceeds the next highest result by 4.67 percentage points. ControlEarth and Seg2Any share the highest CLIP-I score of 0.895, yet ControlEarth exceeds Seg2Any by 5.09 points in mIoU and 6.55 points in SO-mIoU. Although the two methods are equally close to the reference images in CLIP feature similarity at the reported precision, ControlEarth follows the prescribed layout more closely, particularly for ships, cars, and aircraft. Fig.~\ref{fig:fid_miou_somiou} shows this advantage alongside lower FID.

\subsubsection{Visual Comparison with Other Methods}

Fig.~\ref{fig:ours_vs_others} illustrates how the methods interpret the same semantic layout. In the industrial scene, the cluster of circular storage tanks near the lower edge is visible in both the ControlEarth output and the real image. SenseNova-U1.5 renders the tanks bright blue, while the high contrast surfaces produced by Diffusion-4K obscure individual objects. Additionally, the class originally identified as “road” on the left was generated as “water” in SenseNova-U1.5 and GPT-Image-2.5-S. 

The residential scene reveals a different distinction. Several methods recover the curved street, but SenseNova-U1.5 carries the red building labels into the roofs, and GPT-Image-2.5-S gives most houses a similar reddish appearance. It is worth noting that the images generated by Nano-Banana-2.1 contain many “car” objects that should not be present. As a result, even though the generated images are visually appealing, the lack of control leads to the generation of hallucinations, which significantly reduces their quality. ControlEarth follows the same street pattern while retaining the variation in roof color visible in the reference.

The mixed scene in the bottom row tests whether distinct land uses remain recognizable within one image. Immediately east of the ponds, GPT-Image-2.5-S places a large bright roof where the reference shows playing fields. The roof looks plausible in isolation, but it occupies a region that should be vegetation rather than buildings. ControlEarth preserves the playing fields beside the ponds and the road running south of them. Although Nano-Banana-2.1 and GPT-image-2.5-S produce more visually appealing results that better align with human aesthetics. They still fall far short of ControlEarth in terms of precision and fidelity.

\subsubsection{Detail Preservation in Complete 4K Scenes}

Fig.~\ref{fig:ours_vs_real} examines generated airport and residential scenes beside their real counterparts. The five paired enlargements show aircraft, storage tanks, a swimming pool, a car, and a neighborhood containing buildings, cars, and trees. ControlEarth retains recognizable aircraft geometry and circular tank footprints within the airport layout. In the residential scene, the pool boundary, vehicle placement, and relationships among roofs, roads, and vegetation remain distinguishable. The pool and car are recognizable even in the smallest crops, each covering less than $0.4\%$ of the full image. Vehicle colors and roof textures vary between paired images, while their positions follow the prescribed layout. At the scale of the complete image, the runway network and residential street pattern remain continuous.

\subsection{Data Augmentation Benefits Across Tasks}
\label{sec:augmentation_benefits}

\begin{table*}[!t]
\centering
\caption{In-domain performance of two models per task across six downstream tasks. The $0\times$ baseline uses only real training images. At $1\times$ to $4\times$, ControlEarth adds one to four synthetic images per real training image, with the real training and test sets held fixed. Boldface marks the highest value for each metric within each row.}
\label{tab:augmentation_in_domain}
\begingroup
\setlength{\tabcolsep}{4pt}
\renewcommand{\arraystretch}{1.16}
\footnotesize
\resizebox{\textwidth}{!}{%
\begin{tabular}{ccc|ccccc}
\toprule
Task & Model & Metric & $0\times$ (baseline) & $1\times$ & $2\times$ & $3\times$ & $4\times$ \\
\midrule
\multirow{2}{*}{\makecell[c]{Semantic\\Segmentation}} & U-Net~\cite{ronneberger2015u} & \multirow{2}{*}{mIoU / Acc} & 69.76/86.16 & 71.10/86.97 & 72.02/87.29 & 71.88/87.47 & \textbf{72.38}/\textbf{87.64} \\
 & SegFormer~\cite{xie2021segformer} & & 69.01/85.97 & 70.69/86.87 & 71.58/86.87 & 71.98/87.33 & \textbf{72.31}/\textbf{87.64} \\
\midrule
\multirow{2}{*}{\makecell[c]{Object\\Detection}} & F-RCNN~\cite{ren2015fasterrcnn} & \multirow{2}{*}{mAP / mAP$_{50}$ / mAP$_{75}$} & 27.92/47.57/28.14 & 31.49/52.05/32.01 & 32.17/53.01/33.11 & 33.99/55.29/34.76 & \textbf{34.33}/\textbf{55.49}/\textbf{35.67} \\
 & O-RCNN~\cite{xie2021orientedrcnn} & & 27.31/47.91/27.49 & 29.77/50.68/30.66 & 32.92/53.41/34.11 & 33.71/\textbf{55.17}/34.52 & \textbf{34.01}/55.11/\textbf{35.37} \\
\midrule
\multirow{2}{*}{\makecell[c]{Scene\\Classification}} & ResNet~\cite{he2016deep} & \multirow{2}{*}{Acc} & 88.25 & 88.43 & 89.31 & 90.65 & \textbf{91.03} \\
 & ViT~\cite{dosovitskiy2021vit} & & 87.83 & 88.29 & 89.92 & 89.85 & \textbf{90.27} \\
\midrule
\multirow{2}{*}{\makecell[c]{Building\\Extraction}} & U-Net~\cite{ronneberger2015u} & \multirow{2}{*}{Building IoU / F1} & 78.63/88.04 & 79.17/88.37 & 79.23/88.41 & 79.69/88.70 & \textbf{79.71}/\textbf{88.71} \\
 & SegFormer~\cite{xie2021segformer} & & 78.54/87.98 & 79.09/88.32 & 79.41/88.52 & 79.81/88.77 & \textbf{80.00}/\textbf{88.89} \\
\midrule
\multirow{2}{*}{\makecell[c]{Road\\Extraction}} & U-Net~\cite{ronneberger2015u} & \multirow{2}{*}{Road IoU / F1} & 53.81/69.97 & 55.76/71.60 & 56.24/71.99 & 57.02/72.63 & \textbf{57.25}/\textbf{72.81} \\
 & SegFormer~\cite{xie2021segformer} & & 53.17/69.43 & 54.98/70.95 & 55.76/71.60 & 56.53/72.23 & \textbf{57.12}/\textbf{72.71} \\
\midrule
\multirow{2}{*}{\makecell[c]{Flood\\Detection}} & U-Net~\cite{ronneberger2015u} & \multirow{2}{*}{Flood IoU / F1} & 69.92/82.30 & 70.21/82.50 & 70.33/82.58 & 70.71/82.84 & \textbf{70.91}/\textbf{82.98} \\
 & SegFormer~\cite{xie2021segformer} & & 69.77/82.19 & 70.27/82.54 & 70.82/82.92 & \textbf{72.44}/\textbf{84.02} & 71.59/83.44 \\
\bottomrule
\end{tabular}%
}
\endgroup
\end{table*}

\begin{table*}[!t]
\centering
\caption{Few-shot performance across six downstream tasks with 100 real training images and a separate test set of 100 images per task. The $0\times$ baseline uses the real images alone; the $1\times$ to $4\times$ settings add 100, 200, 300, and 400 images generated by ControlEarth, respectively. Boldface marks the highest value for each metric within each row.}
\label{tab:augmentation_few_shot}
\begingroup
\setlength{\tabcolsep}{4pt}
\renewcommand{\arraystretch}{1.16}
\footnotesize
\resizebox{\textwidth}{!}{%
\begin{tabular}{ccc|ccccc}
\toprule
Task & Model & Metric & $0\times$ (baseline) & $1\times$ & $2\times$ & $3\times$ & $4\times$ \\
\midrule
\multirow{2}{*}{\makecell[c]{Semantic\\Segmentation}} & U-Net~\cite{ronneberger2015u} & \multirow{2}{*}{mIoU / Acc} & 42.55/75.81 & 57.41/83.96 & 61.97/85.44 & 64.95/85.49 & \textbf{65.08}/\textbf{85.59} \\
 & SegFormer~\cite{xie2021segformer} & & 59.77/81.72 & 60.72/81.02 & 64.15/84.51 & 63.88/83.45 & \textbf{64.81}/\textbf{84.65} \\
\midrule
\multirow{2}{*}{\makecell[c]{Object\\Detection}} & F-RCNN~\cite{ren2015fasterrcnn} & \multirow{2}{*}{mAP / mAP$_{50}$ / mAP$_{75}$} & 9.41/20.72/7.66 & 13.38/23.72/13.98 & 21.59/35.37/18.44 & 20.04/33.64/20.87 & \textbf{25.35}/\textbf{41.18}/\textbf{27.72} \\
 & O-RCNN~\cite{xie2021orientedrcnn} & & 5.43/14.03/2.82 & 17.37/30.92/15.48 & 17.94/31.34/19.43 & 22.75/37.73/\textbf{23.31} & \textbf{24.63}/\textbf{46.67}/20.93 \\
\midrule
\multirow{2}{*}{\makecell[c]{Scene\\Classification}} & ResNet~\cite{he2016deep} & \multirow{2}{*}{Acc} & 64.00 & 72.00 & 76.00 & 78.00 & \textbf{82.00} \\
 & ViT~\cite{dosovitskiy2021vit} & & 78.00 & 80.00 & 80.00 & 82.00 & \textbf{84.00} \\
\midrule
\multirow{2}{*}{\makecell[c]{Building\\Extraction}} & U-Net~\cite{ronneberger2015u} & \multirow{2}{*}{Building IoU / F1} & 61.41/76.09 & 72.07/83.77 & 74.17/85.17 & \textbf{75.71}/\textbf{86.18} & 75.37/85.96 \\
 & SegFormer~\cite{xie2021segformer} & & 73.04/84.42 & 76.35/86.59 & 76.67/86.79 & 77.33/87.22 & \textbf{77.85}/\textbf{87.55} \\
\midrule
\multirow{2}{*}{\makecell[c]{Road\\Extraction}} & U-Net~\cite{ronneberger2015u} & \multirow{2}{*}{Road IoU / F1} & 37.10/54.12 & 37.36/54.40 & 43.69/60.81 & \textbf{51.46}/\textbf{67.95} & 51.25/67.77 \\
 & SegFormer~\cite{xie2021segformer} & & 40.51/57.66 & 45.42/62.47 & 47.65/64.54 & \textbf{49.16}/\textbf{65.92} & 49.07/65.83 \\
\midrule
\multirow{2}{*}{\makecell[c]{Flood\\Detection}} & U-Net~\cite{ronneberger2015u} & \multirow{2}{*}{Flood IoU / F1} & 49.56/66.27 & 52.56/68.90 & 61.23/75.95 & 61.87/76.44 & \textbf{62.11}/\textbf{76.63} \\
 & SegFormer~\cite{xie2021segformer} & & 58.81/74.06 & 61.41/76.09 & 62.44/76.88 & 62.85/77.19 & \textbf{63.81}/\textbf{77.91} \\
\bottomrule
\end{tabular}%
}
\endgroup
\end{table*}

\begin{figure*}[!t]
    \centering
    \includegraphics[width=1.0\textwidth,pagebox=cropbox]{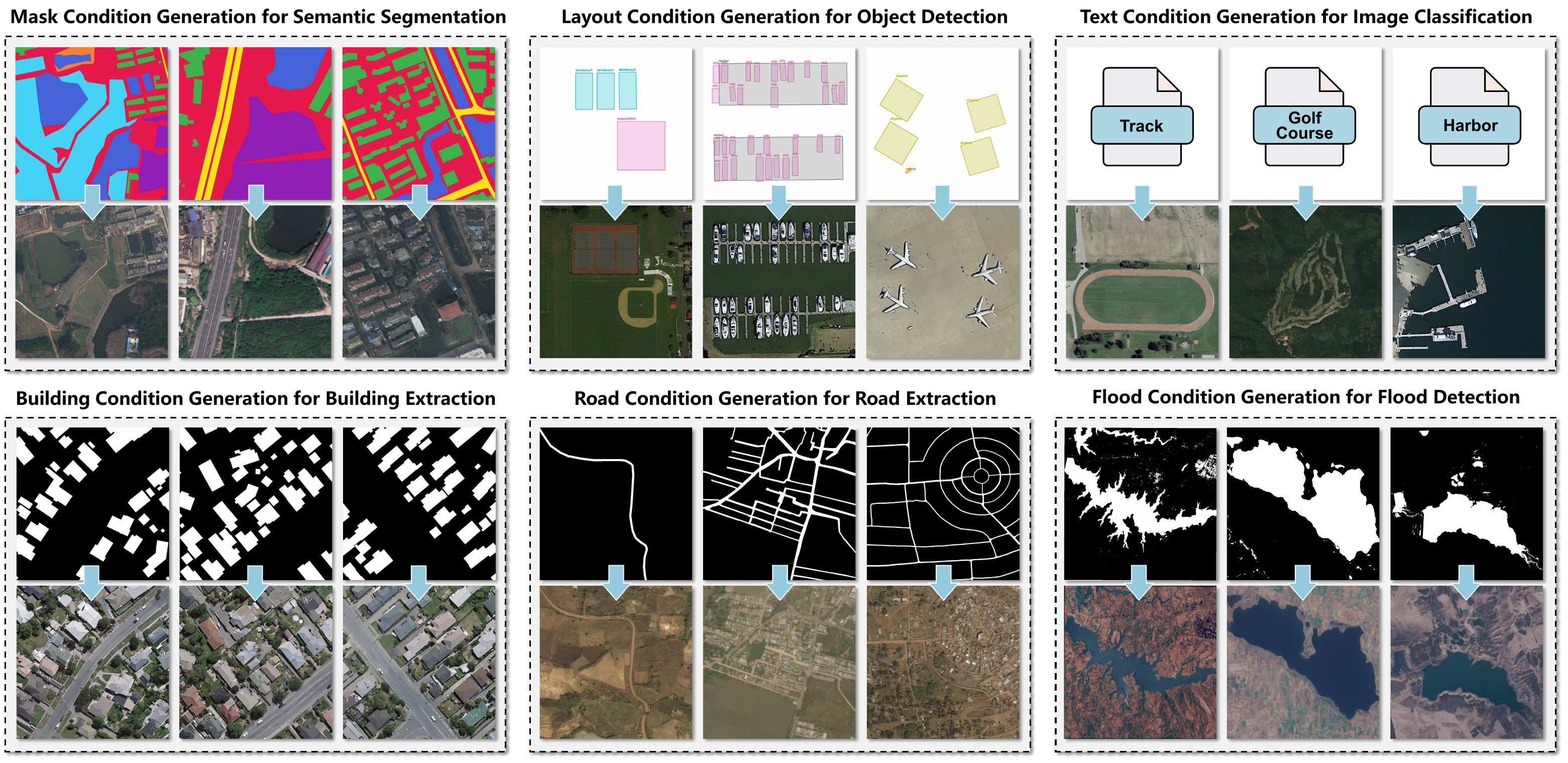}
    \caption{Conditional synthesis for six RS applications. From left to right and top to bottom: semantic segmentation, object detection, image classification, building extraction, road extraction, and flood detection. Each panel pairs the task condition with the corresponding generated image. Dense semantic maps, object layouts, scene descriptions, and binary masks provide different forms of supervision for synthetic data augmentation.}
    \label{fig:downstream}
\end{figure*}

Fig.~\ref{fig:downstream} presents the conditioning interfaces and generated samples for six downstream tasks. Semantic segmentation relies on dense class maps. Object detection instead specifies object categories and spatial layouts through oriented bounding boxes, as shown for sports facilities, ships, and aircraft. For image classification, the generated content can be guided either by the category of the scene or by that of the key objects. For example, a harbor label alone leaves the shoreline geometry and vessel positions unspecified. In contrast, a ship detection layout explicitly prescribes vessel locations, which strengthens controllability and allows users to customize the output. Building extraction, road extraction, and flood detection all employ binary spatial conditions to delineate the target regions. In all three cases, the generated examples preserve building footprints, road trajectories and intersections, and the boundaries indicated by the flood conditions, while filling in the surrounding scene. Each application converts its available conditions into the model input and associates the resulting image with the relevant task supervision. We first compare the generators on detection and segmentation, and then examine the effect of synthetic data volume across tasks and training settings.

\subsubsection{Comparison on Detection and Segmentation}
\label{sec:downstream_generator_comparison}

On DIOR, we follow the evaluation protocol of OF-Diff~\cite{ye2026ofdiff}. For LoveDA, we follow the evaluation protocol of TODSynth~\cite{yang2026todsynth}. However, its public release does not identify the exact labeled training and test sets. We therefore use the LoveDA dataset provided by Earth-Adapter~\cite{hu2026earthadapter} for all methods in Table~\ref{tab:loveda_generator_comparison}.

On DIOR (Table~\ref{tab:dior_generator_comparison}), ControlEarth achieves the lowest FID, KID, and CMMD among the five generators. Although OF-Diff leads in YOLOScore, augmenting the training set with ControlEarth images yields the highest $\mathrm{mAP}_{50}$ on the real test set (55.27\%), surpassing OF-Diff augmentation by 0.83 percentage points. These results indicate that images generated by ControlEarth are more effective for augmenting detector than those produced by the other generators.

On LoveDA (Table~\ref{tab:loveda_generator_comparison}), CRS-Diff achieves a lower FID than TODSynth, 36.29 versus 37.51, yet TODSynth yields a higher downstream mIoU of 64.55\% over 64.11\%. This indicates that higher image generation quality does not necessarily translate into gains in downstream task performance. ControlEarth leads on both measures, with an FID of 33.26 and a segmentation mIoU of 65.27\% on the urban test set. Its advantage also holds for mean class accuracy, which reaches 79.85\%.

Across DIOR and LoveDA, ControlEarth achieves the lowest FID among the generators compared, and its images yield the strongest downstream detection and segmentation results. We next examine how the benefit of augmentation varies across six EO tasks as the number of synthetic images increases, keeping the real training set fixed within each in-domain and few-shot setting. Additionally, we also test whether these benefits extend to four domain transfer directions.

\subsubsection{In Domain Evaluation}

Within each setting, we fix the real training and test sets and vary only the number of generated images. The $0\times$ baseline uses the $N_{\mathrm{real}}$ real training images alone. At $k\times$ augmentation, we add $kN_{\mathrm{real}}$ generated images, with $k\in\{1,2,3,4\}$. In the few-shot experiments, $N_{\mathrm{real}}=100$.

Tables~\ref{tab:augmentation_in_domain} to~\ref{tab:augmentation_ood} report the corresponding task metrics on a percentage scale. In these three tables, higher values are better for every metric. Boldface identifies the maximum across augmentation ratios independently for each metric within a model row, including ties. Improvements reported below are absolute percentage point differences from the corresponding $0\times$ baseline.

\begin{figure}[!t]
    \centering
    \includegraphics[width=\columnwidth,pagebox=cropbox]{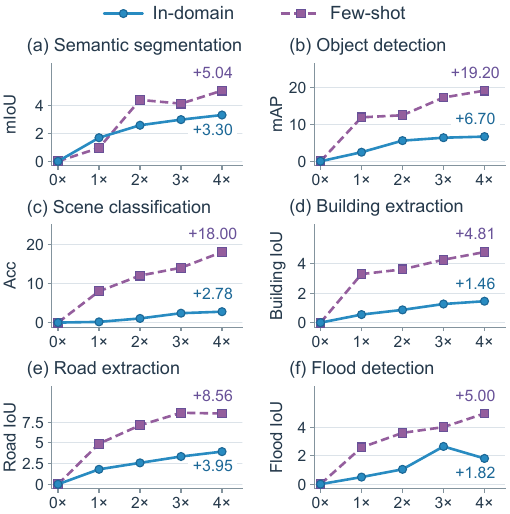}
    \caption{Downstream performance gains as the ratio of synthetic to real training images increases from $0\times$ to $4\times$. Gains are measured relative to training on real images alone.}
    \label{fig:augmentation_gains}
\end{figure}

Fig.~\ref{fig:augmentation_gains} compares augmentation gains across six tasks. We use SegFormer for semantic segmentation, building extraction, road extraction, and flood detection; O-RCNN for object detection; and ResNet for scene classification. At $4\times$, gains over the respective real-only baselines are larger in the few-shot setting than in the in-domain setting for all six tasks. Detection mAP improves by 19.20 points in the few-shot setting versus 6.70 points in-domain, while the corresponding gains in classification accuracy are 18.00 and 2.78 points.

Table~\ref{tab:augmentation_in_domain} shows that $4\times$ augmentation improves every reported metric over the corresponding baseline across all six tasks and both models per task. Semantic segmentation mIoU increases by 2.62 and 3.30 points for U-Net and SegFormer, respectively, while detection mAP improves by 6.41 points for F-RCNN and 6.70 points for O-RCNN. Classification accuracy increases by 2.78 points for ResNet and 2.44 points for ViT. Building, road, and flood extraction also benefit, although the gains vary by task and architecture. SegFormer's road IoU gains exceed its building IoU gains at all four augmentation ratios (3.95 versus 1.46 percentage points at $4\times$). For flood detection, SegFormer peaks at $3\times$ with an IoU of 72.44 and an F1 score of 84.02.

\begin{table*}[!t]
\centering
\caption{Effect of ControlEarth augmentation on semantic segmentation under four domain transfers: rural to urban and urban to rural within LoveDA, and both directions between Potsdam and RescueNet. Each entry reports mIoU and pixel accuracy (\%) on the target test set. Columns give the ratio of synthetic to real training images, with $0\times$ denoting training on real images alone. Boldface marks the highest value for each metric within each row.}
\label{tab:augmentation_ood}
\begingroup
\setlength{\tabcolsep}{4pt}
\renewcommand{\arraystretch}{1.16}
\footnotesize
\resizebox{\textwidth}{!}{%
\begin{tabular}{cccc|ccccc}
\toprule
\makecell[c]{Training\\dataset} & \makecell[c]{OOD test\\dataset} & Method type & Model & $0\times$ (baseline) & $1\times$ & $2\times$ & $3\times$ & $4\times$ \\
\midrule
\multirow{4}{*}{\makecell[c]{LoveDA\\(Rural)}} & \multirow{4}{*}{\makecell[c]{LoveDA\\(Urban)}} & \multirow{2}{*}{\makecell[c]{Segmentation\\methods}} & U-Net~\cite{ronneberger2015u} & 37.34/61.75 & 38.31/63.36 & 38.70/61.39 & 40.32/64.73 & \textbf{40.66}/\textbf{66.71} \\
 &  &  & SegFormer~\cite{xie2021segformer} & 39.99/69.41 & 41.31/69.08 & 41.52/69.46 & 42.27/70.04 & \textbf{43.94}/\textbf{70.72} \\
\cmidrule(lr){3-9}
 &  & \multirow{2}{*}{\makecell[c]{Domain generalizable\\methods}} & CrossEarth~\cite{gong2026crossearth} & 54.27/79.62 & 55.31/81.33 & 56.72/82.06 & 57.83/83.29 & \textbf{58.21}/\textbf{83.96} \\
 &  &  & Earth-Adapter~\cite{hu2026earthadapter} & 55.26/81.03 & 57.23/83.91 & 57.21/83.77 & 58.69/85.30 & \textbf{59.17}/\textbf{86.52} \\
\midrule
\multirow{4}{*}{\makecell[c]{LoveDA\\(Urban)}} & \multirow{4}{*}{\makecell[c]{LoveDA\\(Rural)}} & \multirow{2}{*}{\makecell[c]{Segmentation\\methods}} & U-Net~\cite{ronneberger2015u} & 7.25/23.93 & 16.84/47.95 & 22.28/51.59 & \textbf{26.70}/\textbf{54.40} & 25.66/54.39 \\
 &  &  & SegFormer~\cite{xie2021segformer} & 27.57/52.16 & 29.15/56.38 & 31.68/\textbf{57.71} & 31.98/57.48 & \textbf{32.61}/57.70 \\
\cmidrule(lr){3-9}
 &  & \multirow{2}{*}{\makecell[c]{Domain generalizable\\methods}} & CrossEarth~\cite{gong2026crossearth} & 43.16/66.82 & 44.17/67.75 & 45.63/69.02 & 46.17/70.29 & \textbf{46.82}/\textbf{71.13} \\
 &  &  & Earth-Adapter~\cite{hu2026earthadapter} & 44.27/68.15 & 46.06/70.42 & 47.92/73.11 & \textbf{48.95}/\textbf{75.08} & 47.85/74.81 \\
\midrule
\multirow{4}{*}{Potsdam} & \multirow{4}{*}{RescueNet} & \multirow{2}{*}{\makecell[c]{Segmentation\\methods}} & U-Net~\cite{ronneberger2015u} & 18.78/50.10 & 22.22/58.65 & 24.31/61.54 & 26.05/63.05 & \textbf{27.18}/\textbf{65.13} \\
 &  &  & SegFormer~\cite{xie2021segformer} & 24.54/58.69 & 27.45/\textbf{59.28} & 27.02/58.05 & 25.32/58.45 & \textbf{28.67}/59.04 \\
\cmidrule(lr){3-9}
 &  & \multirow{2}{*}{\makecell[c]{Domain generalizable\\methods}} & CrossEarth~\cite{gong2026crossearth} & 44.61/69.03 & 44.89/69.74 & 46.25/71.39 & 46.92/71.88 & \textbf{47.26}/\textbf{72.17} \\
 &  &  & Earth-Adapter~\cite{hu2026earthadapter} & 46.01/70.98 & 47.26/71.75 & 48.82/72.58 & \textbf{49.23}/\textbf{73.05} & 48.91/72.79 \\
\midrule
\multirow{4}{*}{RescueNet} & \multirow{4}{*}{Potsdam} & \multirow{2}{*}{\makecell[c]{Segmentation\\methods}} & U-Net~\cite{ronneberger2015u} & 12.79/23.62 & 13.85/25.55 & 14.21/26.18 & 14.26/26.68 & \textbf{15.85}/\textbf{29.92} \\
 &  &  & SegFormer~\cite{xie2021segformer} & 16.06/23.62 & 17.90/25.71 & 16.57/22.48 & 18.86/24.55 & \textbf{20.36}/\textbf{27.07} \\
\cmidrule(lr){3-9}
 &  & \multirow{2}{*}{\makecell[c]{Domain generalizable\\methods}} & CrossEarth~\cite{gong2026crossearth} & 42.87/63.97 & 42.05/63.29 & 44.18/65.63 & 45.82/\textbf{66.71} & \textbf{45.93}/66.69 \\
 &  &  & Earth-Adapter~\cite{hu2026earthadapter} & 43.54/65.33 & 44.26/65.17 & 45.71/67.27 & 46.26/69.08 & \textbf{46.92}/\textbf{69.88} \\
\bottomrule
\end{tabular}%
}
\endgroup
\end{table*}

\subsubsection{Few Shot Evaluation}
For each task, we keep the limited real training set and the held-out test set fixed while varying the ratio of generated to real training images. As shown in Table~\ref{tab:augmentation_few_shot}, every reported metric improves over its real-only baseline at $4\times$. For semantic segmentation, U-Net mIoU rises from 42.55 to 65.08, a gain of 22.53 points. Detection mAP increases from 9.41 to 25.35 for F-RCNN and from 5.43 to 24.63 for O-RCNN, while ResNet classification accuracy rises from 64.00 to 82.00.
At $4\times$, U-Net gains 13.96, 14.15, and 12.55 IoU points on building extraction, road extraction, and flood detection, respectively. Building and road extraction reach similar gains at different rates. At $1\times$, building IoU is already 10.66 points above baseline, whereas road IoU improves by just 0.26 points. By $3\times$, both gains exceed 14 points. The response also varies by metric: O-RCNN attains its highest mAP at $4\times$, but its highest mAP$_{75}$ at $3\times$. SegFormer segmentation accuracy falls from 81.72 to 81.02 at $1\times$ before exceeding its baseline at every higher ratio.
Experiments demonstrate that data generated by ControlEarth can effectively improve the performance of various downstream tasks in the few-shot setting.

\subsubsection{Out of Distribution and Cross Domain Evaluation}
We adopt the cross domain category settings of CrossEarth. LoveDA rural and urban domains share the same semantic categories. For Potsdam and RescueNet, labels are harmonized into five evaluation classes: impervious surface, building, tree, car, and clutter, following the mapping specified in the CrossEarth supplementary material.
Table~\ref{tab:augmentation_ood} evaluates four directed transfers between distinct training and test domains, using both segmentation models and domain generalizable methods. At $4\times$, all 16 combinations of model and transfer direction improve over their respective baselines in both mIoU and accuracy. For LoveDA rural to urban transfer, the mIoU gains range from 3.32 to 3.95 points across the four models. In the reverse direction, U-Net increases from 7.25 to 25.66 mIoU, although its maximum of 26.70 occurs at $3\times$. Both domain generalization methods also benefit. Across the four transfers, $4\times$ augmentation adds 2.65 to 3.94 mIoU points for CrossEarth and 2.90 to 3.91 points for Earth-Adapter. For the transfer from Potsdam to RescueNet, SegFormer gains 4.13 mIoU points but only 0.35 accuracy points at $4\times$, with its highest accuracy occurring at $1\times$.
Experiments show that, beyond the in-domain setting, ControlEarth-generated data also improves downstream task performance in cross-domain scenarios.

\subsection{Ablation Studies}
\label{final ablation}

\subsubsection{Inference Ablation of Conditioning Components}

Table~\ref{tab:conditioning_ablation} evaluates RSB, SC, and CTS through inference interventions on the standard trained model. All variants share the same checkpoint and evaluation set, generate images at $4096\times4096$ pixels, and retain MERHA. Inference is performed on a single NVIDIA H200 GPU with a batch size of one. SC comprises condition image construction, encoding, and feature injection. CTS selects tokens from this structural input and is applicable only when SC is enabled. A dash denotes an inapplicable entry. Alongside the six quality metrics, we report the mean condition token count $N_C$ over the evaluation set, peak inference memory, and time per denoising step.

\begin{table*}[!t]
\centering
\caption{Inference ablation of Regional Semantic Binding (RSB), Structural Conditioning (SC), and Condition Token Selection (CTS). Best and second-best values are bold and underlined, respectively.}
\label{tab:conditioning_ablation}
\begingroup
\footnotesize
\setlength{\tabcolsep}{3.2pt}
\renewcommand{\arraystretch}{1.22}
\setlength{\arrayrulewidth}{0.25pt}

\begin{tabular*}{\textwidth}{@{\extracolsep{\fill}}
>{\centering\arraybackslash}p{0.045\textwidth}
>{\centering\arraybackslash}p{0.045\textwidth}
>{\centering\arraybackslash}p{0.045\textwidth}|cccccc|ccc@{}}
\toprule
RSB & SC & CTS &
FID$\downarrow$ & SSIM$\uparrow$ & LPIPS$\downarrow$ &
CLIP-I$\uparrow$ & mIoU$\uparrow$ & SO-mIoU$\uparrow$ &
Mean $N_C\downarrow$ &
Peak memory (GiB)$\downarrow$ &
Time/step (s)$\downarrow$ \\
\midrule
\ding{55} & \ding{55} & \textemdash &
37.28 & 0.287 & 0.721 & 0.802 & 13.26 & 4.26 &
\textemdash & \textbf{39.72} & \textbf{59.4} \\

\ding{51} & \ding{55} & \textemdash &
29.26 & 0.305 & 0.622 & 0.845 & 36.29 & 24.63 &
\textemdash & 44.92 & 69.8 \\

\ding{55} & \ding{51} & \ding{55} &
31.54 & 0.311 & 0.522 & 0.865 & 28.77 & 19.28 &
\underline{16,384} & 49.26 & 88.2 \\

\ding{51} & \ding{51} & \ding{55} &
\underline{20.91} & \textbf{0.324} & \underline{0.515} &
\textbf{0.897} & \textbf{43.41} & \underline{35.75} &
\underline{16,384} & 50.77 & 89.5 \\

\ding{55} & \ding{51} & \ding{51} &
29.33 & 0.312 & 0.525 & 0.883 & 32.76 & 21.53 &
\textbf{6,914} & 43.25 & 69.5 \\
\midrule
\ding{51} & \ding{51} & \ding{51} &
\textbf{20.85} & \underline{0.322} & \textbf{0.509} &
\underline{0.895} & \underline{43.36} & \textbf{35.77} &
\textbf{6,914} & \underline{43.23} & \underline{69.2} \\
\bottomrule
\end{tabular*}
\endgroup
\end{table*}

RSB and SC provide complementary guidance during generation. Without SC, retaining RSB raises mIoU from 13.26\% to 36.29\% and SO-mIoU from 4.26\% to 24.63\%, demonstrating the value of explicit regional correspondence. Retaining SC alone reduces LPIPS from 0.721 to 0.522 and increases mIoU to 28.77\%, showing that encoded structural features also improve perceptual correspondence and layout adherence. Using both RSB and SC achieves FID 20.91 and mIoU 43.41\%, outperforming either component alone across all six quality metrics. These results show that the trained model uses both regional text binding and structural features for accurate conditional synthesis.

With both RSB and SC enabled, CTS reduces the mean condition token count from 16,384 to 6,914, a reduction of 57.8\%. Inference peak memory decreases from 50.77 to 43.23~GiB (14.9\%), while time per denoising step falls from 89.50 to 69.20~s (22.7\%). The six quality metrics remain close: FID improves from 20.91 to 20.85 and LPIPS from 0.515 to 0.509, while mIoU changes from 43.41\% to 43.36\%. SSIM and CLIP-I each decrease by 0.002, and SO-mIoU increases from 35.75\% to 35.77\%. CTS therefore substantially reduces the condition sequence and inference overhead while maintaining comparable generation quality.

\subsubsection{Memory Feasibility of 4K Generation}

Table~\ref{tab:merha_feasibility} compares three implementations with the same regional access rules. Base uses a joint attention mask. Both MERHA variants partition image attention into global visual and regional text branches and use the same fusion rule. Without OLSE, each query block stores scores over all visual keys to compute the global log normalizer; full MERHA accumulates it over successive key blocks.

On the H200, Base uses 123.5~GB at $2048\times2048$, the largest training size at which it can generate an image. At $3072\times3072$, Base runs out of memory (OOM), whereas both MERHA variants complete generation. At this size, OLSE reduces peak memory by 14.3\% relative to MERHA without OLSE. At $4096\times4096$, only MERHA with OLSE completes generation under the training memory budget.

\begin{table}[!t]
\centering
\caption{Peak GPU memory usage during full-canvas training at different image resolutions.}
\label{tab:merha_feasibility}
\begingroup
\footnotesize
\setlength{\tabcolsep}{2pt}
\renewcommand{\arraystretch}{1.15}
\begin{tabular*}{\columnwidth}{@{\extracolsep{\fill}}lccccc@{}}
\toprule
Implementation & $512^2$ & $1024^2$ & $2048^2$ & $3072^2$ & $4096^2$ \\
\midrule
Base             & 36.7 & 50.6 & 123.5 & OOM   & OOM   \\
MERHA (w/o OLSE) & 30.3 & 44.3 & 88.9  & 137.2 & OOM   \\
MERHA (w/ OLSE)  & 19.7 & 34.5 & 60.7  & 117.6 & 139.4 \\
\bottomrule
\end{tabular*}
\endgroup
\end{table}

\subsubsection{Sensitivity to the Small Object Loss Weight}

We vary the loss weight $\lambda_{\mathrm{so}}$ in Eq.~\eqref{eq:flow_objective} for ship, car, and aircraft regions during 4K training. A weight of 1 treats all latent locations equally, whereas larger values emphasize velocity prediction errors within the designated regions. Table~\ref{tab:small_object_weight} reports IoU scores averaged over three runs. Raising the weight from 1 to 2 improves IoU for all three categories, with the largest gain for cars (2.30 percentage points). SO-mIoU rises by 1.90 points and overall mIoU by 0.54 points. At a weight of 3, SO-mIoU changes little (35.79\% versus 35.78\% at 2), while overall mIoU falls from 43.35\% to 43.29\%. We therefore use $\lambda_{\mathrm{so}}=2$, which yields the highest overall mIoU and the highest aircraft IoU among the three settings.

\begin{table}[!t]
\centering
\caption{Sensitivity to the small object loss weight. IoU scores (\%) are averaged over three runs.}
\label{tab:small_object_weight}
\begingroup
\footnotesize
\setlength{\tabcolsep}{2pt}
\renewcommand{\arraystretch}{1.12}
\begin{tabular*}{\columnwidth}{@{\extracolsep{\fill}}cccccc@{}}
\toprule
$\lambda_{\mathrm{so}}$ & Ship & Car & Aircraft & SO-mIoU & mIoU \\
\midrule
1 & 14.63 & 45.97 & 41.05 & 33.88 & 42.81 \\
2 & 16.36 & 48.27 & \textbf{42.70} & 35.78 & \textbf{43.35} \\
3 & \textbf{16.38} & \textbf{48.32} & 42.67 & \textbf{35.79} & 43.29 \\
\bottomrule
\end{tabular*}
\endgroup
\end{table}

\section{Conclusion}

We presented ControlEarth, a framework that generates $4096\times4096$ Earth observation images directly from semantic layouts. The model binds category prompts to their designated regions and uses structural cues to preserve object shapes and region boundaries. Its memory efficient regional hybrid attention allows each image token to draw on visual context from the entire scene while attending only to the regional text permitted at its location. We also constructed ControlEarth-4K, a collection of 161,012 aerial and satellite images, each paired with a dense semantic map of the same extent. These pairs capture both broad land cover patterns and the locations of individual objects within their surrounding scene.

Against 26 competing methods, ControlEarth achieves the best results on 10 of 12 generation metrics. With the real training sets held fixed, adding four synthetic images per real image improves semantic segmentation, object detection, scene classification, building extraction, road extraction, and flood detection in both in-domain and few-shot settings. The gains extend to segmentation across four domain transfers. Together, these findings show that control over the content and spatial organization of a complete 4K scene yields synthetic imagery that is useful for training Earth observation models.

%
%
%

\bibliographystyle{IEEEtran}
\bibliography{reference}

\end{document}